%% file: main.tex
\documentclass{article}
\usepackage[preprint]{neurips/neurips_2025}
\makeatletter\renewcommand{\@noticestring}{}\makeatother  % no "Preprint." footer
\input{iclr/math_commands.tex}

\usepackage[utf8]{inputenc}
\usepackage[T1]{fontenc}
\usepackage{amsmath,amsfonts,booktabs,graphicx,xcolor,nicefrac,microtype}
\usepackage[font=small,labelfont=bf]{caption}
\definecolor{linkblue}{rgb}{0.21,0.49,0.74}
\usepackage{xcolor,colortbl,array,tabularx,multirow}
\newcolumntype{C}{>{\centering\arraybackslash}X}
\definecolor{oursrow}{RGB}{238,243,251}
\definecolor{refgray}{RGB}{125,125,135}
\usepackage[breaklinks,colorlinks,allcolors=linkblue]{hyperref}
\usepackage{url}
\usepackage{cleveref}
\usepackage[section]{placeins}  % floats stay inside their section


\usepackage{xspace}
\providecommand{\eg}{\emph{e.g.}\xspace}

\newcommand{\rqanswer}[1]{\par\smallskip\noindent\colorbox{oursrow}{\parbox{\dimexpr\linewidth-2\fboxsep\relax}{\textbf{Findings.} #1}}\par\smallskip}
\newcommand{\takeaway}[1]{\par\smallskip\noindent\colorbox{oursrow}{\parbox{\dimexpr\linewidth-2\fboxsep\relax}{#1}}\par\smallskip}
\usepackage{pifont}
\newcommand{\cmark}{\textcolor[RGB]{30,130,60}{\ding{51}}}
\newcommand{\xmark}{\textcolor[RGB]{190,60,50}{\ding{55}}}
\newcommand{\pmark}{\textcolor[RGB]{200,140,20}{$\triangle$}}
\newcommand{\dobj}{BLIP3D-Real}
\newcommand{\dsynth}{BLIP3D-Synthetic}

\title{BLIP-3D: Fully Open Recipe and Data for \\ Unified Text-to-3D and Image-to-3D Generation}

\author{\textbf{\small Weikai Huang$^{1,4}$ \hspace{0.55em} An Yan$^{4}$ \hspace{0.55em} Luyu Yang$^{4}$ \hspace{0.55em} Jieyu Zhang$^{1}$ \hspace{0.55em} Ziqi Ma$^{2}$} \\
\textbf{\small Sijun Li$^{1}$ \hspace{0.55em} Jared Darlington$^{1}$ \hspace{0.55em} Hongqiao Chen$^{2}$ \hspace{0.55em} Bohao Chen$^{1}$ \hspace{0.55em} Chenhao Zheng$^{1,4}$ \hspace{0.55em} Letian Zhang$^{4}$} \\
\textbf{\small Silvio Savarese$^{4}$ \hspace{0.55em} Georgia Gkioxari$^{2}$ \hspace{0.55em} Zhongzheng Ren$^{3}$ \hspace{0.55em} Ranjay Krishna$^{1}$ \hspace{0.55em} Zeyuan Chen$^{4}$ \hspace{0.55em} Ran Xu$^{4}$} \\[4pt]
{\normalfont $^1$University of Washington \quad $^2$Caltech \quad $^3$UNC-Chapel Hill \quad $^4$Salesforce AI Research} \\[6pt]
{\normalfont\small Code: \href{https://github.com/SalesforceAIResearch/BLIP-3D}{github.com/SalesforceAIResearch/BLIP-3D}} \\
{\normalfont\small Models \& data: \href{https://huggingface.co/collections/weikaih/blip-3d-6b0f63cc734f543f1bf202f4}{huggingface.co/collections/weikaih/blip-3d}}}

\makeatletter\renewcommand{\@toptitlebar}{\vskip 0.2in}\renewcommand{\@bottomtitlebar}{\vskip 0.2in}\makeatother
\begin{document}
\maketitle

\begin{figure}[h]
\centering
\includegraphics[width=\textwidth]{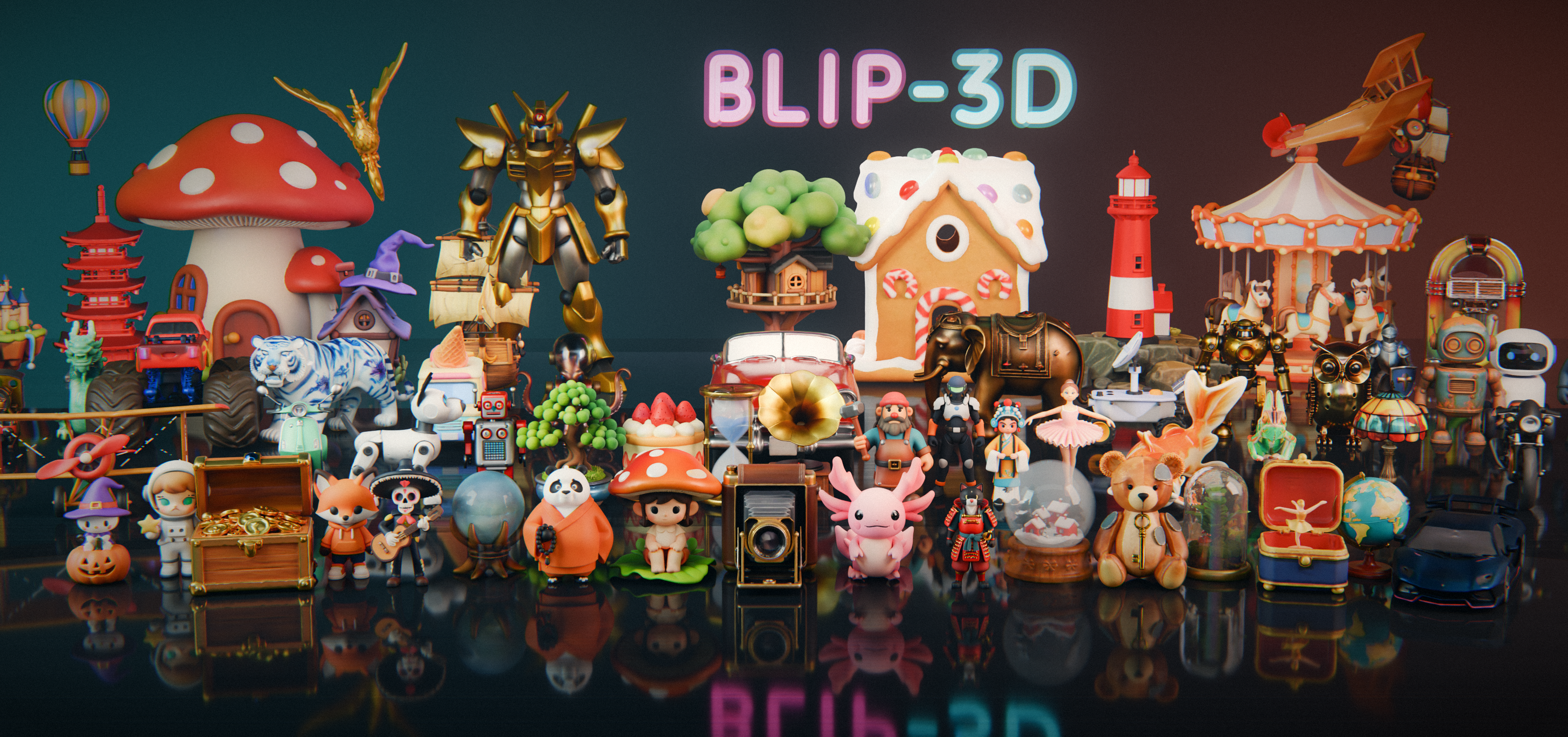}
\caption{\textbf{BLIP-3D asset showcase.} A curated gallery of image-to-3D outputs spanning stylized characters, architecture, vehicles, and objects with varied surface materials, rendered with physically based lighting. The neon sign is a title element, not a generated asset.}
\label{fig:teaser}
\end{figure}

\input{sec_technical_report/00_abstract}

\input{sec_technical_report/01_introduction}

\input{sec_technical_report/02_model}

\input{sec_technical_report/03_data}

\input{sec_technical_report/06_analysis}

\input{sec_technical_report/05_results}
\input{sec_technical_report/07_downstream}

\input{sec_technical_report/08_related}

\input{sec_technical_report/10_conclusion}

\bibliography{main}
\bibliographystyle{iclr/iclr2027_conference}

\clearpage
\appendix
\input{sec_technical_report/A_appendix}

\end{document}

%% file: iclr/math_commands.tex
\usepackage{amsmath,amsfonts,bm}

\def\eqref#1{equation~\ref{#1}}
\def\1{\bm{1}}

\DeclareMathAlphabet{\mathsfit}{\encodingdefault}{\sfdefault}{m}{sl}
\SetMathAlphabet{\mathsfit}{bold}{\encodingdefault}{\sfdefault}{bx}{n}

%% file: sec_technical_report/00_abstract.tex
\begin{abstract}
Generating 3D assets from text, images, or multiple views requires reconciling semantic understanding with geometric precision. Yet existing 3D generators largely specialize in individual input modalities, and it remains unclear how to unify them without sacrificing generation quality. We introduce \textbf{BLIP-3D}, a unified model for text-to-3D, image-to-3D, and multi-view-to-3D generation. BLIP-3D conditions a shared native 3D generator on complementary vision-language and dense visual representations. To train it, we release two datasets: \textbf{BLIP3D-Real}, 646K real assets sampled from Sketchfab and Software Heritage that we filter, clean, and annotate with multi-granularity captions and per-part material descriptions, and \textbf{BLIP3D-Synthetic}, 482K new synthetic assets for concepts that real collections lack. Beyond unifying these tasks, we systematically investigate the representations, architectures, and data needed for unified 3D generation. Our analysis reveals that dense visual features are essential for geometric fidelity, while vision-language representations improve material generation and compositional understanding. Surprisingly, text and images largely share the same generative computations, but fusing the stages of 3D generation offers little benefit over a cascaded architecture. Across three tasks, BLIP-3D outperforms strong open baselines: in image-to-3D it improves geometry and all seven material metrics, and annotators prefer it in 60\% of comparisons, against 22\% for the next model; in text-to-3D it is closest to the reference objects, preferred in 67\% of comparisons, and binds attributes to the right parts in 90\% of compositional prompts, against 58\% for TRELLIS-text; and with four unposed views it raises opposite-side similarity from .804 to .858. We release weights, data, benchmark, and code.
\end{abstract}

%% file: sec_technical_report/01_introduction.tex
\section{Introduction}
\begin{table}[t]
\centering
\footnotesize
\caption{\textbf{Open native 3D generators:} BLIP-3D covers all five capabilities with one model and releases its weights, code, and data. \pmark\ partial. Text: a separate text model (TRELLIS) or DiT branch (TIGON). Multi-view: training-free fusion. Code: inference only. Data: a subset, or a toolkit only. Mesh texturing: materials for an existing mesh. Material: assets that supervise appearance (RGB for TRELLIS and TIGON, else PBR); none: geometry only. $^\ast$ Includes closed-source internal assets. $^\dagger$ Includes 0.48M synthetic assets.}
\label{tab:compare}
\setlength{\tabcolsep}{3.6pt}\renewcommand{\arraystretch}{1.0}%
\resizebox{\textwidth}{!}{%
\begin{tabular}{l ccccc rr ccc}
\toprule
 & \multicolumn{5}{c}{Capabilities} & \multicolumn{2}{c}{Training assets} & \multicolumn{3}{c}{Released} \\
\cmidrule(lr){2-6}\cmidrule(lr){7-8}\cmidrule(l){9-11}
Model & Text & Image & Multi-view & \shortstack{Mesh\\texturing} & \shortstack{PBR\\texture} & 3D & Material & Weights & Code & Data \\
\midrule
TRELLIS~\citep{xiang2025structured3dlatentsscalable}            & \pmark & \cmark & \pmark & \xmark & \xmark & 0.50M & 0.50M & \cmark & \cmark & \cmark \\
TRELLIS.2~\citep{xiang2025nativecompactstructuredlatents}         & \xmark & \cmark & \xmark & \cmark & \cmark & 0.98M & 0.74M & \cmark & \cmark & \pmark \\
Hunyuan3D 2.1~\citep{hunyuan3d2025hunyuan3d21imageshighfidelity}  & \xmark & \cmark & \xmark & \cmark & \cmark & \multicolumn{2}{c}{closed-source} & \cmark & \cmark & \xmark \\
Step1X-3D~\citep{li2025step1x3dhighfidelitycontrollablegeneration}         & \xmark & \cmark & \xmark & \cmark & \xmark & 2M$^\ast$ & 0.03M & \cmark & \cmark & \pmark \\
TripoSG~\citep{li2025triposghighfidelity3dshape}            & \xmark & \cmark & \xmark & \xmark & \xmark & 2M    & none  & \cmark & \pmark & \xmark \\
ShapeLLM-Omni~\citep{ye2025shapellmomninativemultimodalllm} & \cmark & \cmark & \xmark & \xmark & \xmark & 0.71M$^\ast$ & none  & \cmark & \pmark & \pmark \\
TIGON~\citep{cen2026textimageconditioned3dgeneration}                & \pmark & \cmark & \xmark & \xmark & \xmark & 0.50M & 0.50M & \cmark & \pmark & \cmark \\
\midrule
\rowcolor{oursrow} BLIP-3D (ours)  & \cmark & \cmark & \cmark & \cmark & \cmark & 1.92M$^\dagger$ & 1.52M$^\dagger$ & \cmark & \cmark & \cmark \\
\bottomrule
\end{tabular}}
\end{table}

Creating a 3D asset can begin in different ways. A game designer might describe an imaginary creature~\citep{poole2022dreamfusiontextto3dusing2d,lin2023magic3dhighresolutiontextto3dcontent}; an artist might reconstruct an object from a photograph~\citep{liu2023zero1to3zeroshotimage3d,long2023wonder3dsingleimage3d}; and an augmented reality application might recover geometry from multiple views~\citep{yao2018mvsnetdepthinferenceunstructured,wang2024dust3rgeometric3dvision}. Each input provides different information: text specifies semantic properties but leaves geometry ambiguous; a single image constrains visible shape and appearance but not hidden surfaces; and multiple views provide complementary geometric evidence. Ideally, a single generative model should support all three interfaces.

Unifying these capabilities raises fundamental questions. How can a model preserve the geometric precision of visual inputs while understanding compositional language? Can text and images share a common 3D generative representation? What architecture and training data would support both? Recent 3D generators address only parts of this problem. TRELLIS.2~\citep{xiang2025nativecompactstructuredlatents} and Hunyuan3D 2.1~\citep{hunyuan3d2025hunyuan3d21imageshighfidelity} generate assets from images, while TRELLIS-text~\citep{xiang2025structured3dlatentsscalable} uses text alone. Models supporting both modalities either maintain separate branches~\citep{cen2026textimageconditioned3dgeneration} or only generate low-quality, non-PBR assets~\citep{ye2025shapellmomninativemultimodalllm}. Lifting 2D-generated images~\citep{imageteam2026zimageefficientimagegeneration,wu2025qwenimagetechnicalreport} inherits 2D's limits; text and images must condition 3D natively~\citep{ye2026hunyuan3dbuffalo10unifiedmultimodal}. In contrast, image generation has successfully unified text and image inputs using vision--language models~\citep{chen2025blip3ofamilyfullyopen,deng2025emergingpropertiesunifiedmultimodal,pan2025transfermodalitiesmetaqueries,wu2025qwenimagetechnicalreport}. Whether this approach extends to 3D, where precise geometry and materials must be recovered, remains unclear.

We introduce \textbf{BLIP-3D}, a unified model for text-to-3D, image-to-3D, and multi-view-to-3D generation. Our approach addresses three technical challenges.

First, \textit{conditioning must preserve both semantic and geometric information}. Vision--language representations capture semantic content but lack the spatial precision needed for 3D reconstruction, while dense visual features provide geometry without compositional language understanding. BLIP-3D combines Qwen3-VL-2B and DINOv3 to condition a shared generative backbone, allowing us to study how the two modalities interact and how language controls individual object parts.

Second, \textit{the generator must model 3D structure, geometric detail, and materials}. We adopt the native 3D latents of TRELLIS.2~\citep{xiang2025nativecompactstructuredlatents}, which encode high-resolution geometry and PBR materials. Three separate DiTs generate them in a cascade, with no feedback from later stages. Recent work unifies stages in a single latent~\citep{wu2025unilat3dgeometryappearanceunifiedlatents} or model~\citep{duisterhof2026modalityforcingscalablespatial}. We test whether fusing the three DiTs into a joint DiT helps.

Third, \textit{training requires diverse 3D assets with detailed semantic annotations}. Existing collections have limited coverage and often lack compositional descriptions. We construct and release \textbf{\dobj{}}, 646K real assets sampled from Sketchfab and Software Heritage that we filter, clean, and annotate with multi-granularity captions and per-part materials. We complement it with \textbf{\dsynth{}}, 482K synthetic assets generated through a text-to-image-to-3D pipeline to expand coverage of rare concepts. Both collections are curated using open models.

Through systematic experiments, we uncover several insights into unified 3D generation (Section~\ref{sec:analysis}). Dense visual features are essential for geometry, while vision--language features improve material fidelity. Text and images largely share the same generative computations ($r=.87$ correlation in cross-attention head usage), with a small set of image-specific heads. Compositional language representations bind attributes to individual object parts, while synthetic training data improves generalization to rare concepts. Surprisingly, fusing all generation stages into one transformer offers little benefit: the cascaded architecture better preserves material, text, and multi-view fidelity.

We evaluate BLIP-3D on \textbf{blip3d-test200}, our new benchmark of 200 held-out reference assets, achieving state-of-the-art performance among the evaluated open models across all three tasks. For image-to-3D, BLIP-3D outperforms TRELLIS.2 and Hunyuan3D 2.1 in geometry and all seven material metrics, reducing LPIPS from .191 to .165. For text-to-3D, it achieves the highest reference fidelity and correctly binds colors to object parts in \textbf{90\%} of compositional prompts, compared with 58\% for TRELLIS-text and at most 68\% for two-stage pipelines. For multi-view-to-3D, four unposed views improve opposite-side similarity from .804 to .858, surpassing TRELLIS. Together, these results demonstrate that a single native 3D model can unify semantic creation, visual reconstruction, and multi-view refinement with meaningful architecture designs and specific data curation.

%% file: sec_technical_report/02_model.tex
\section{Design Space}
\label{sec:method}
\begin{figure}[!htbp]
\centering
\includegraphics[width=\textwidth]{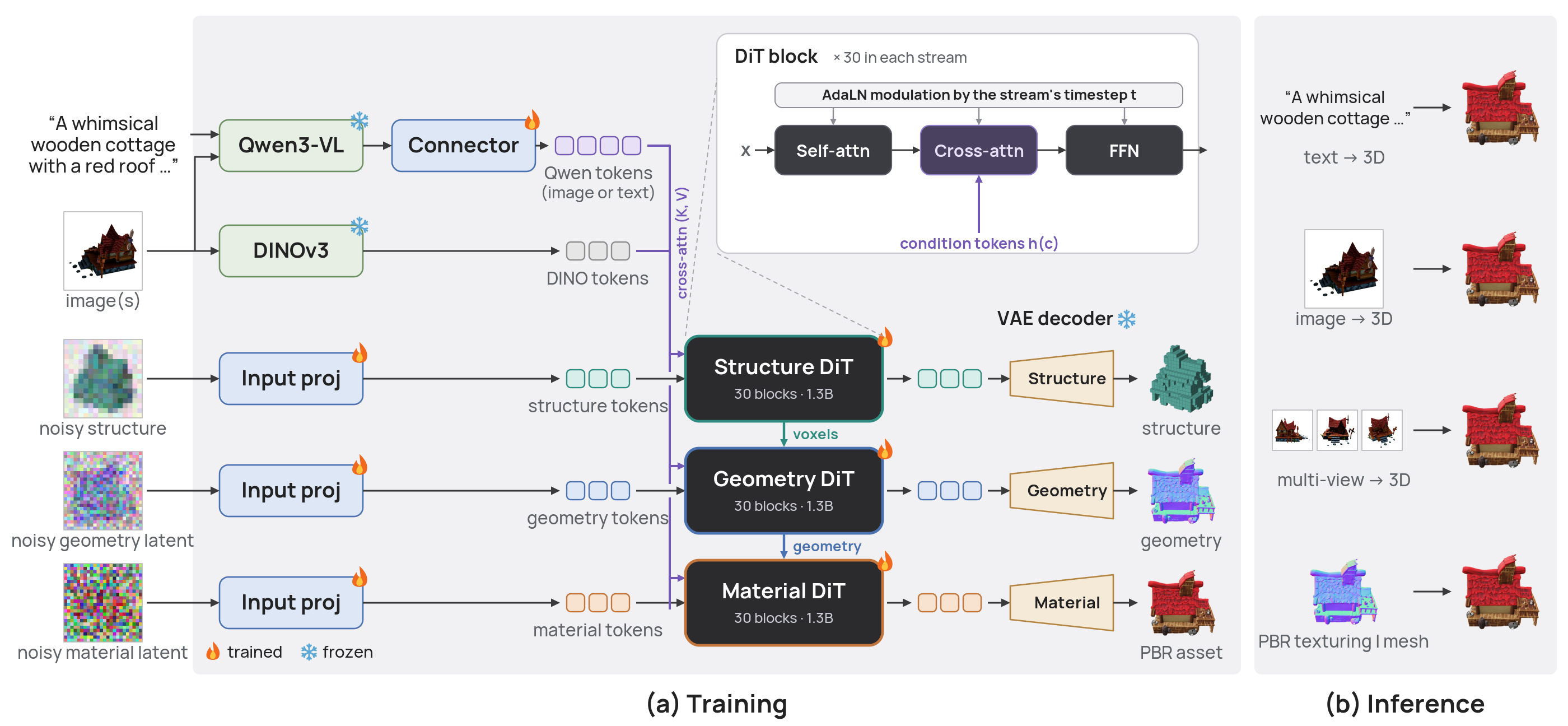}
\caption{\textbf{BLIP-3D architecture:} one conditioning interface serves text, single-image, and multi-view input. (a) Training: frozen Qwen3-VL and DINOv3 encoders turn the input into condition tokens $h(c)$, with a trained connector mapping the Qwen3-VL states to the token width. Three stream DiTs denoise the structure, geometry, and material latents in sequence; geometry lives on the voxels of the structure, and material on the geometry. Every block of every stream reads $h(c)$ through cross-attention and is modulated by its stream's timestep. The frozen VAE decoders turn the latents into the asset. (b) Inference: the same weights serve text, single-image, and multi-view input, and the material stream also textures a given mesh.}
\label{fig:architecture}
\end{figure}

A unified 3D generator must choose its condition encoders, the organization of its generation stages, and its training data. This section lays out the options, Section~\ref{sec:analysis} compares them, and Section~\ref{sec:exp} evaluates the result, BLIP-3D (Figure~\ref{fig:architecture}).

\paragraph{Representation.} An asset is generated as three latents in sequence: a sparse structure $S$, geometric detail $G$, and material $M$. The 3D representation and its autoencoders are the O-Voxel and VAEs of TRELLIS.2~\citep{xiang2025nativecompactstructuredlatents}, whose frozen decoders turn the latents into a mesh with base color, metallic, and roughness maps. We adopt them because they are native to 3D and scalable. The generator reads condition tokens $h(c)$ of text or of any number of images.

\paragraph{Choice 1: condition encoders.} Unified image generators condition on a vision--language model alone~\citep{pan2025transfermodalitiesmetaqueries,chen2025blip3ofamilyfullyopen,wu2025qwenimagetechnicalreport}, and native 3D generators on dense visual features alone, which offer no text path~\citep{xiang2025nativecompactstructuredlatents,hunyuan3d2025hunyuan3d21imageshighfidelity}. We consider each encoder and their combination. A frozen Qwen3-VL-2B~\citep{bai2025qwen3vltechnicalreport} encodes the prompt or each reference image through a trainable connector; for images, a frozen DINOv3 ViT-L/16~\citep{siméoni2025dinov3} adds dense patch tokens. A hashed, near-orthogonal view code, shared by an image's DINOv3 and Qwen3-VL tokens, marks which image a token comes from, so any number of unposed views is accepted. Training drops DINOv3 for 30\% of the image examples (Qwen3-VL for 10\%), so images also train the path that text uses (Q2, Q3).

\paragraph{Choice 2: training data.} We compare three nested mixtures: the TRELLIS data, plus our real \dobj{}, plus our synthetic \dsynth{} (Section~\ref{sec:data}; Q4).

\paragraph{Choice 3: cascaded or joint generation.} A \emph{cascaded} generator has one stream network per latent, run in sequence:
\begin{equation}
S \sim p_S\big(\cdot \mid h(c)\big), \qquad G \sim p_G\big(\cdot \mid S,\, h(c)\big), \qquad M \sim p_M\big(\cdot \mid S, G,\, h(c)\big),
\label{eq:stagewise}
\end{equation}
where each $p_j$ is a rectified-flow DiT that cross-attends to $h(c)$ and is initialized from the corresponding TRELLIS.2 generator. The \emph{joint} design merges the three streams into one DiT whose self-attention spans all streams~\citep{esser2024scalingrectifiedflowtransformers,bao2023transformerfitsdistributionsmultimodal,chen2024diffusionforcingnexttokenprediction} and trains them jointly with per-stream timesteps (Appendix~\ref{app:sec:fused}). Q5 compares the two.

\paragraph{Training.} The connectors are first aligned with the generator frozen. The cascade then trains on real-caption text (60\%), synthetic-caption text (10\%), one image (15\%), and two to four images (15\%), at batch size 256, learning rate $2\times10^{-5}$, and a warmup-stable-decay schedule: each stream for 300k steps, ending in a 6k-step decay. The joint design continues from the structure stream and from geometry and material streams trained to 300k steps (Appendices~\ref{app:sec:model} and~\ref{app:sec:training}; ablations in Appendix~\ref{app:sec:ablations}).

%% file: sec_technical_report/03_data.tex
\section{Data}
\label{sec:data}
\begin{figure}[!htbp]
\centering
\includegraphics[width=\textwidth]{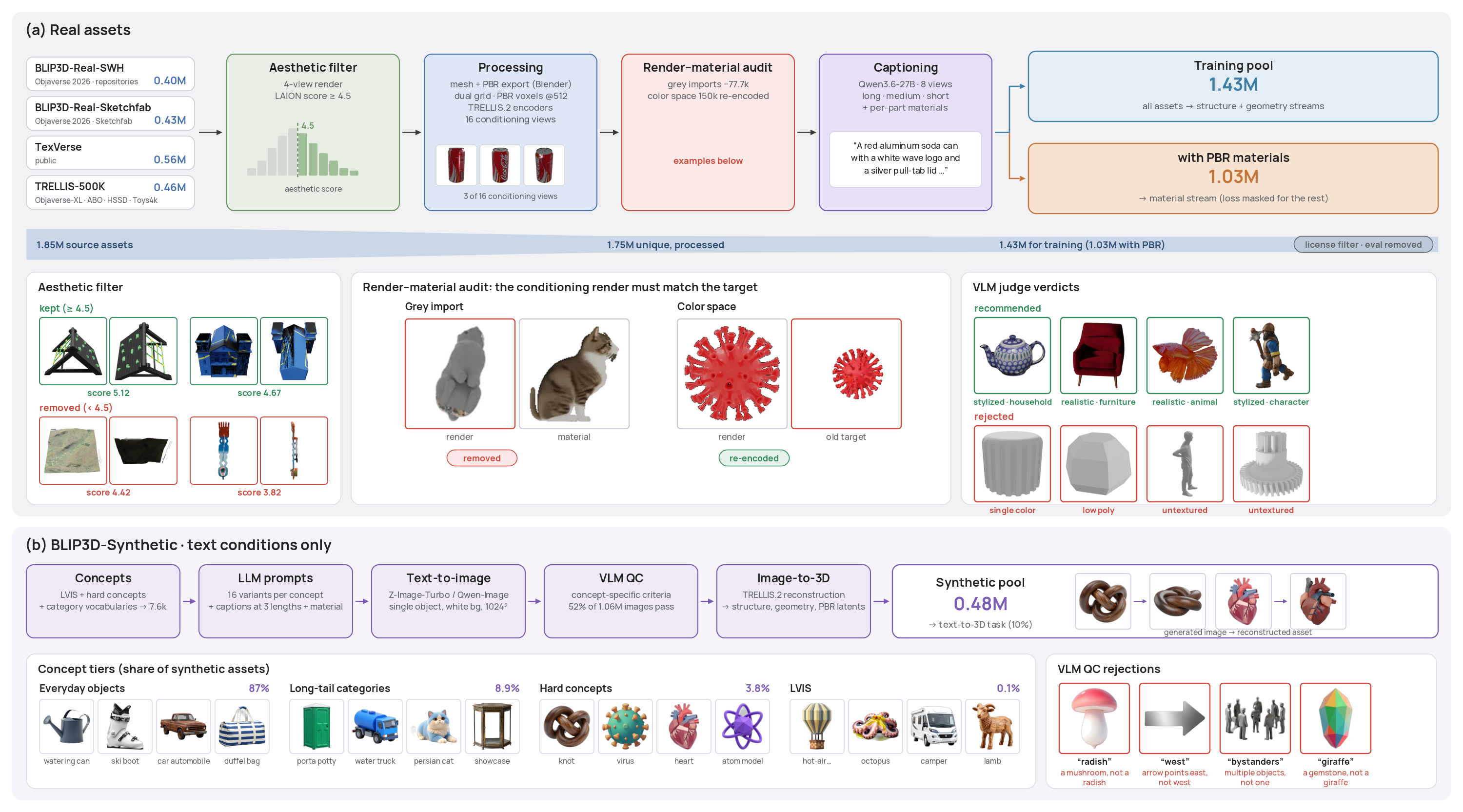}
\caption{\textbf{Data pipeline:} two pipelines build \dobj{} and \dsynth{}. (a) Real assets from four sources pass an aesthetic filter, TRELLIS.2 processing, a render--material audit, and captioning; all 1.43M assets train the structure and geometry streams, and the 1.03M with PBR materials also supervise the material stream. Bottom: examples for each filter, with real assets and scores. (b) \dsynth{} covers rare concepts: generated images that pass a vision-language QC are reconstructed into 3D and used only with text conditions. Bottom: generated images from each concept tier and QC rejections with the judge's reason.}
\label{fig:data}
\end{figure}

\begin{figure}[!htbp]
\centering
\includegraphics[width=\textwidth]{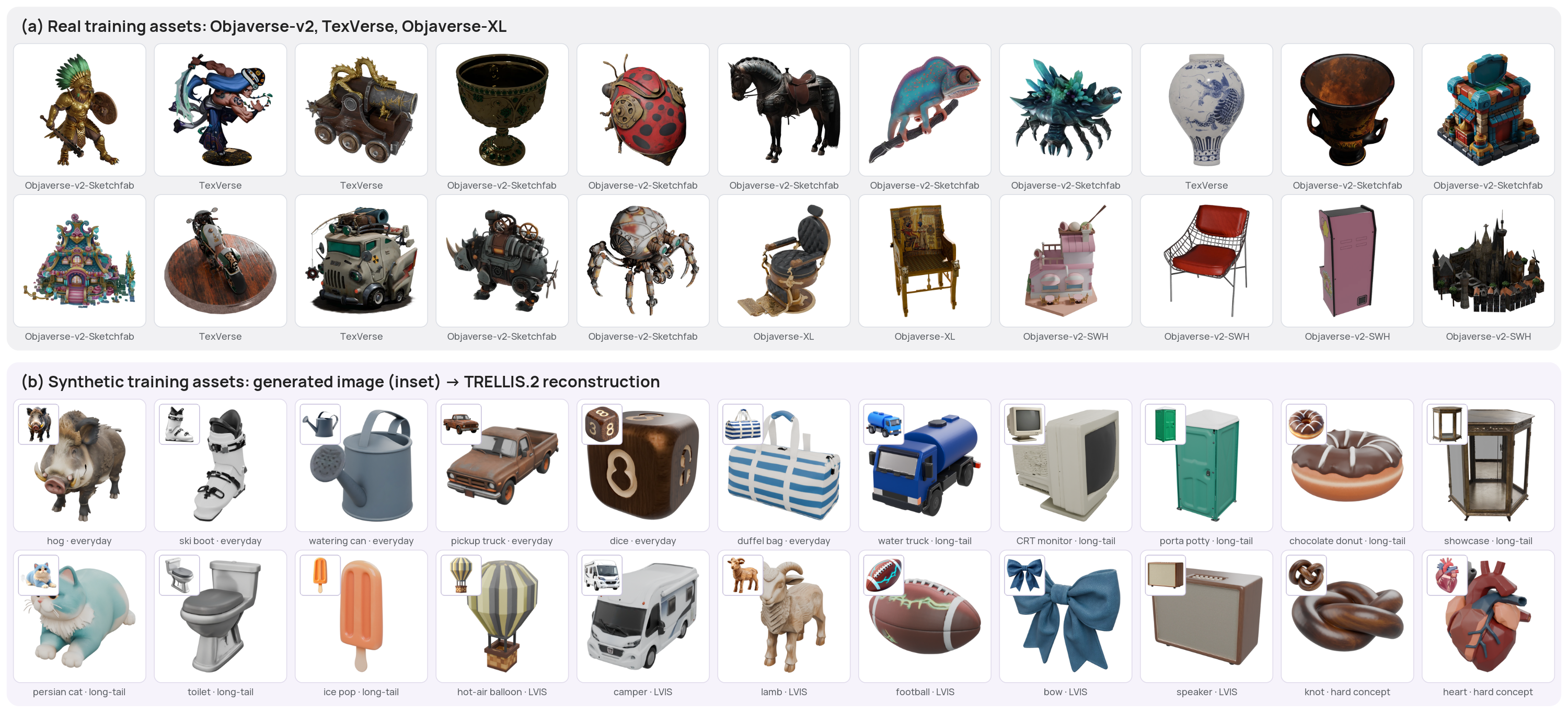}
\caption{\textbf{Training assets:} the real collections cover detailed everyday objects, and \dsynth{} covers rare concepts. (a) High-quality real assets from the final training pool, shown with their own conditioning renders. (b) Synthetic assets: each tile shows the reconstructed 3D asset and, inset, the generated image it was reconstructed from; labels give the concept and its tier.}
\label{fig:data_gallery}
\end{figure}

We build two new collections, each with its own pipeline: \dobj{}, real assets sampled from Sketchfab and Software Heritage that we filter, clean, and caption, and \dsynth{}, synthetic assets for concepts that real collections lack. Together with the re-processed TRELLIS-500K and TexVerse, they give 1.92M training assets, 1.43M real and 0.48M synthetic (Figure~\ref{fig:data}, Table~\ref{tab:data}); Figure~\ref{fig:data_gallery} shows examples of both.

\begin{table}[!htbp]
\centering
\footnotesize
\caption{\textbf{Training data:} the two new collections contribute 1.13M of the 1.92M training assets. Unique assets per source after quality and license filtering, repair, and removal of all evaluation assets.}
\label{tab:data}
\setlength{\tabcolsep}{5pt}\renewcommand{\arraystretch}{1.18}%
\resizebox{\ifdim\width>\linewidth\linewidth\else\width\fi}{!}{%
\begin{tabular}{l r r}
\toprule
Source & Assets & with PBR \\
\midrule
TexVerse~\citep{zhang2025texverseuniverse3dobjects} (re-processed) & 494{,}287 & 388{,}713 \\
\dobj{} (Sketchfab, Software Heritage) & 646{,}328 & 494{,}647 \\
TRELLIS-500K~\citep{xiang2025structured3dlatentsscalable} & 293{,}213 & 151{,}476 \\
\midrule
\rowcolor{oursrow} Real total & 1{,}433{,}828 & 1{,}034{,}836 \\
\dsynth{} (text only) & 481{,}995 & 481{,}993 \\
\bottomrule
\end{tabular}}
\end{table}

\paragraph{\dobj{}: filtering and annotation.} \dobj{} samples real 3D models from Sketchfab and from public code repositories (Software Heritage). We keep the Sketchfab models that pass an aesthetic check (427k) and the repository meshes that a vision-language judge (Qwen3.6-27B) recommends (398k), and process them with TRELLIS-500K~\citep{xiang2025structured3dlatentsscalable} (Objaverse-XL~\citep{deitke2023objaversexluniverse10m3d}, ABO~\citep{collins2022abodatasetbenchmarksrealworld}, HSSD~\citep{khanna2023habitatsyntheticscenesdataset}, Toys4k~\citep{stojanov2021usingshapecategorizelowshot}) and TexVerse~\citep{zhang2025texverseuniverse3dobjects}. Every asset is encoded into the three TRELLIS.2 latents and rendered from 16 conditioning views (Blender Cycles, $1024^2$, random field of view and lights); as in TRELLIS.2 training, assets with an aesthetic score below 4.5, a proxy for asset quality, are discarded (LAION predictor~\citep{schuhmann2022laion5bopenlargescaledataset} at selection, the judge's score in training). The same judge writes long, medium, and short captions and a per-part material description from eight views. The structure and geometry streams train on the whole pool and the material stream on assets with PBR materials (Appendix~\ref{app:sec:data}). Held-out validation and test splits and all evaluation assets are removed from every pool.

\paragraph{Render--material consistency.} Conditioning images and target materials must agree, or the model learns to ignore the image or to invent colors. A render--material audit removes assets whose renders are grey while their materials are colorful (77.7k assets), detected from render and material saturation, and re-encodes base-color factors stored in linear space so that targets match their renders (150k assets).

\paragraph{\dsynth{}: synthetic concepts.} Real collections lack many concepts, from rare animals to mathematical surfaces. For such concepts, Qwen3.6-27B writes prompts and captions, Z-Image-Turbo~\citep{imageteam2026zimageefficientimagegeneration} and Qwen-Image~\citep{wu2025qwenimagetechnicalreport} render single objects, a vision-language judge keeps 52\% of the 1.06M images, and TRELLIS.2 reconstructs them. Concept coverage limits text, not images: an image already shows the shape of an unfamiliar object, whereas a caption gives only its name. The 482k resulting assets, covering 7.6k concepts, are therefore used only with text (10\% of samples).

%% file: sec_technical_report/06_analysis.tex
\section{Analysis}
\label{sec:analysis}
Five questions examine the three choices of Section~\ref{sec:method}: Q1--Q3 the condition encoders (Choice~1), Q4 the training data (Choice~2), and Q5 cascaded or joint generation (Choice~3).

\takeaway{\textbf{Research questions.}
\begin{itemize}\setlength{\itemsep}{2pt}\setlength{\leftskip}{0pt}
\item[\textbf{Q1}] Do image- and text-to-3D require different input encoders? (Section~\ref{sec:rq_cond})
\item[\textbf{Q2}] Do image- and text-to-3D use the same parts of the generator? (Section~\ref{sec:rq_heads})
\item[\textbf{Q3}] What makes BLIP-3D follow compositional prompts? (Section~\ref{sec:rq_textpath})
\item[\textbf{Q4}] What does each data source contribute? (Section~\ref{sec:rq_data})
\item[\textbf{Q5}] Does fusing the cascaded DiTs into one DiT help? (Section~\ref{sec:rq_unified})
\end{itemize}}

\subsection{Evaluation setup}
\label{sec:protocol}
\paragraph{Benchmark.} Prior evaluations use old and simple public sets such as Toys4k~\citep{stojanov2021usingshapecategorizelowshot}, which training pools later absorb, unreleased subsets, or AI-generated images without a reference asset, so they risk data leakage or cannot be scored objectively. \emph{blip3d-test200} has 200 assets from 169 artists, selected to cover as many kinds of objects as possible: 15 categories with at most 20 assets each. They appear in no training set: none is in Objaverse-XL~\citep{deitke2023objaversexluniverse10m3d}, TexVerse~\citep{zhang2025texverseuniverse3dobjects}, or our training data, none shares a content hash or exact geometry with a training asset, and each has a structure-latent cosine similarity below 0.95 to every training asset. The same objects serve all three tasks: each method receives the same conditioning render, caption, or set of views, with seed 0. The analysis uses \emph{blip3d-val200}, 200 development assets built the same way and disjoint from it (Appendix~\ref{app:sec:data}); Q5 uses both sets.

\paragraph{Metrics.} We score every output against the decoded reference asset. Geometry is compared after a shared alignment (Chamfer distance CD, F-score, normal consistency NC, 95th-percentile Hausdorff HD95). For material, every method textures the same reference geometry, so that shape errors do not leak into appearance (LPIPS, CLIP-I, PSNR, SSIM, and FID-type scores over the dataset). Text-to-3D adds Hungarian-CLIP (H-CLIP)~\citep{cen2026textimageconditioned3dgeneration} between generated and reference renders, and multi-view conditioning measures the side that the input image does not show.

\paragraph{Reference-based evaluation.} Prior work scores 3D generation mostly against the prompt, with CLIP similarity between renders and text~\citep{hessel2022clipscorereferencefreeevaluationmetric,xiang2025structured3dlatentsscalable} or ULIP-2 and Uni3D similarity between surface points and the text or input image~\citep{zhao2026hunyuan3d20scalingdiffusion,hunyuan3d2026hy3dbenchgeneration3dassets}. Our benchmark has a reference asset for every input, so we base every conclusion on the reference asset and report prompt-only scores for comparison with prior work (for images, Table~\ref{app:tab:image_e2e}) and where no reference exists (Q4).\label{sec:prompt_only}

\paragraph{Baselines.} We compare with the strongest open native generators for each task: TRELLIS.2~\citep{xiang2025nativecompactstructuredlatents} and Hunyuan3D 2.1~\citep{hunyuan3d2025hunyuan3d21imageshighfidelity} for a single image, TRELLIS-text-XL~\citep{xiang2025structured3dlatentsscalable}, TIGON~\citep{cen2026textimageconditioned3dgeneration}, and ShapeLLM-Omni~\citep{ye2025shapellmomninativemultimodalllm} for text, and the multi-image mode of TRELLIS for several views. For text we add the common two-stage route: Z-Image-Turbo~\citep{imageteam2026zimageefficientimagegeneration} generates an image of the prompt and TRELLIS.2 or Hunyuan3D 2.1 lifts it to 3D. Every method runs its released code and weights and is evaluated at resolution 512 (Appendix~\ref{app:sec:eval}).

\paragraph{Probes.} Q1--Q3 probe the trained generator; Q4 and Q5 retrain it. \emph{Output probes} change the condition and score the generated assets. \emph{Guidance probes} noise a reference latent to $x_t$, $t\in\{0.9,0.6,0.3\}$, and measure the guidance $g=v(x_t\mid c)-v(x_t\mid\emptyset)$ while one component changes: an encoder's tokens, a set of cross-attention heads, or the caption. Comparisons are paired; the appendix gives the full protocol and measurements (Appendices~\ref{app:sec:analysis} and~\ref{app:sec:probe_setup}).

\subsection{Q1: Do image- and text-to-3D require different input encoders?}
\label{sec:rq_cond}
\begin{table}[!htbp]
\centering
\footnotesize
\caption{\textbf{Condition encoders:} image geometry requires DINOv3, and Qwen3-VL adds material fidelity. blip3d-val200 ($n=200$), one encoder removed at inference. $^*$\,paired $p<.05$ against both encoders.}
\label{tab:abl_cond}
\setlength{\tabcolsep}{5pt}\renewcommand{\arraystretch}{1.18}%
\resizebox{\ifdim\width>\linewidth\linewidth\else\width\fi}{!}{%
\begin{tabular}{l l ccc cccc}
\toprule
 & & \multicolumn{3}{c}{Geometry} & \multicolumn{4}{c}{Material (reference geometry)} \\
\cmidrule(lr){3-5}\cmidrule(lr){6-9}
Input & Encoders & CD$\downarrow$ & F@0.01$\uparrow$ & NC$\uparrow$ & CLIP-I$\uparrow$ & LPIPS$\downarrow$ & PSNR$\uparrow$ & SSIM$\uparrow$ \\
\midrule
\rowcolor{oursrow} 1 view & DINOv3 + Qwen3-VL & .0264 & .658 & .733 & .952 & .171 & 15.97 & .559 \\
 & DINOv3 only & .0274 & .644 & .742$^*$ & .950$^*$ & .182$^*$ & 15.61$^*$ & .547$^*$ \\
 & Qwen3-VL only & .0439$^*$ & .481$^*$ & .674$^*$ & .942$^*$ & .216$^*$ & 14.27$^*$ & .483$^*$ \\
\midrule
\rowcolor{oursrow} 4 views & DINOv3 + Qwen3-VL & \textbf{.0179} & \textbf{.754} & .763 & \textbf{.958} & \textbf{.149} & \textbf{16.92} & \textbf{.599} \\
 & DINOv3 only & .0199 & .733$^*$ & \textbf{.764} & .957$^*$ & .152$^*$ & 16.84 & .595$^*$ \\
 & Qwen3-VL only & .0373$^*$ & .506$^*$ & .691$^*$ & .945$^*$ & .208$^*$ & 14.55$^*$ & .498$^*$ \\
\bottomrule
\end{tabular}}
\end{table}

Without DINOv3, geometry collapses: F@0.01 falls from .658 to .481 with one view (Table~\ref{tab:abl_cond}). Since training drops DINOv3 for 30\% of the examples, the model can generate from Qwen3-VL alone, so the collapse shows that Qwen3-VL tokens lack the spatial detail shape requires. Qwen3-VL (dropped for 10\%) in turn improves material: without it, LPIPS rises from .171 to .182 and PSNR falls by 0.36\,dB with one view ($p<10^{-4}$), while geometry changes little. Guidance probes show when each acts (Fig.~\ref{app:fig:noise_stage}): at high noise, where the coarse shape is laid out, the guidance depends more on DINOv3 in all three streams; at low noise, where details are refined, it depends more on Qwen3-VL.
\rqanswer{Yes. Image-to-3D needs both encoders and text-to-3D only Qwen3-VL. Image geometry needs dense, spatially indexed features, which a vision-language encoder lacks: DINOv3 carries shape and dominates the high-noise steps, and Qwen3-VL adds material detail and dominates the low-noise steps.}

\subsection{Q2: Do image- and text-to-3D use the same parts of the generator?}
\label{sec:rq_heads}
\begin{figure}[!htbp]
\centering
\begin{minipage}[t]{.485\textwidth}
\centering
\includegraphics[width=\linewidth]{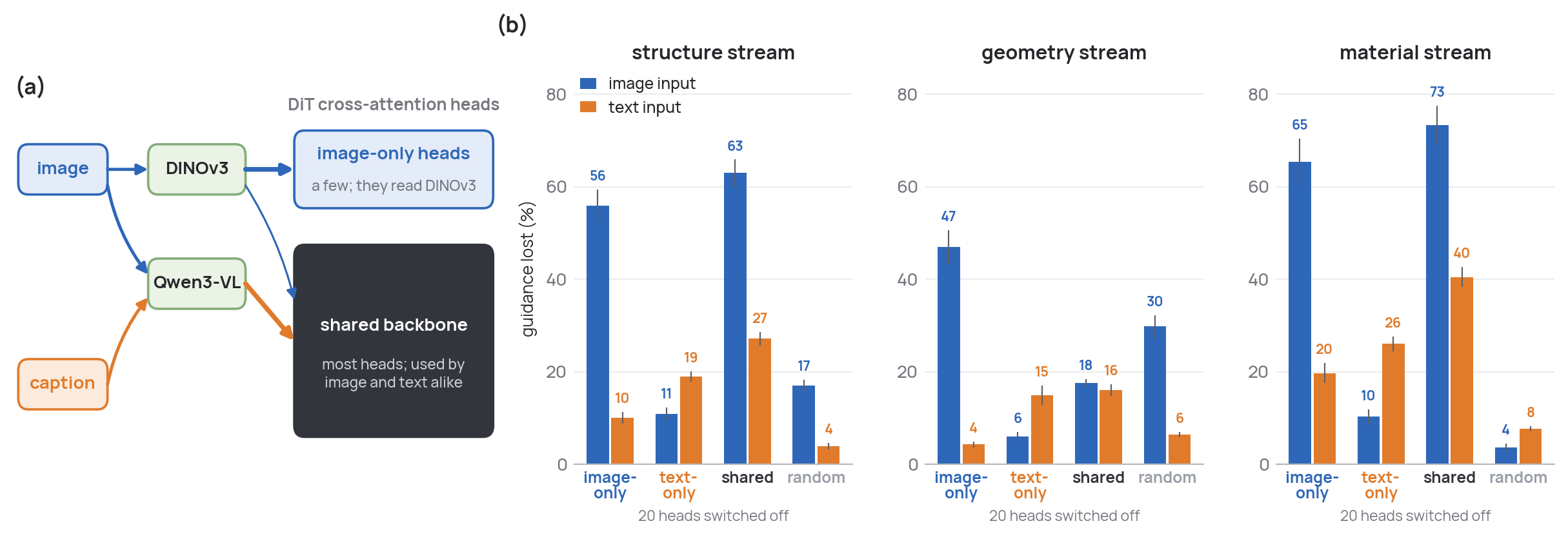}
\caption{\textbf{Shared backbone:} images and text use one set of heads, and images add a few heads that read DINOv3. (a) Images enter through both encoders, captions through Qwen3-VL alone. (b) Guidance lost with 20 heads switched off, for image (blue) and text (orange); $n=60$ objects at three noise levels, 95\% intervals.}
\label{fig:backbone}
\end{minipage}\hfill
\begin{minipage}[t]{.485\textwidth}
\centering
\includegraphics[width=\linewidth]{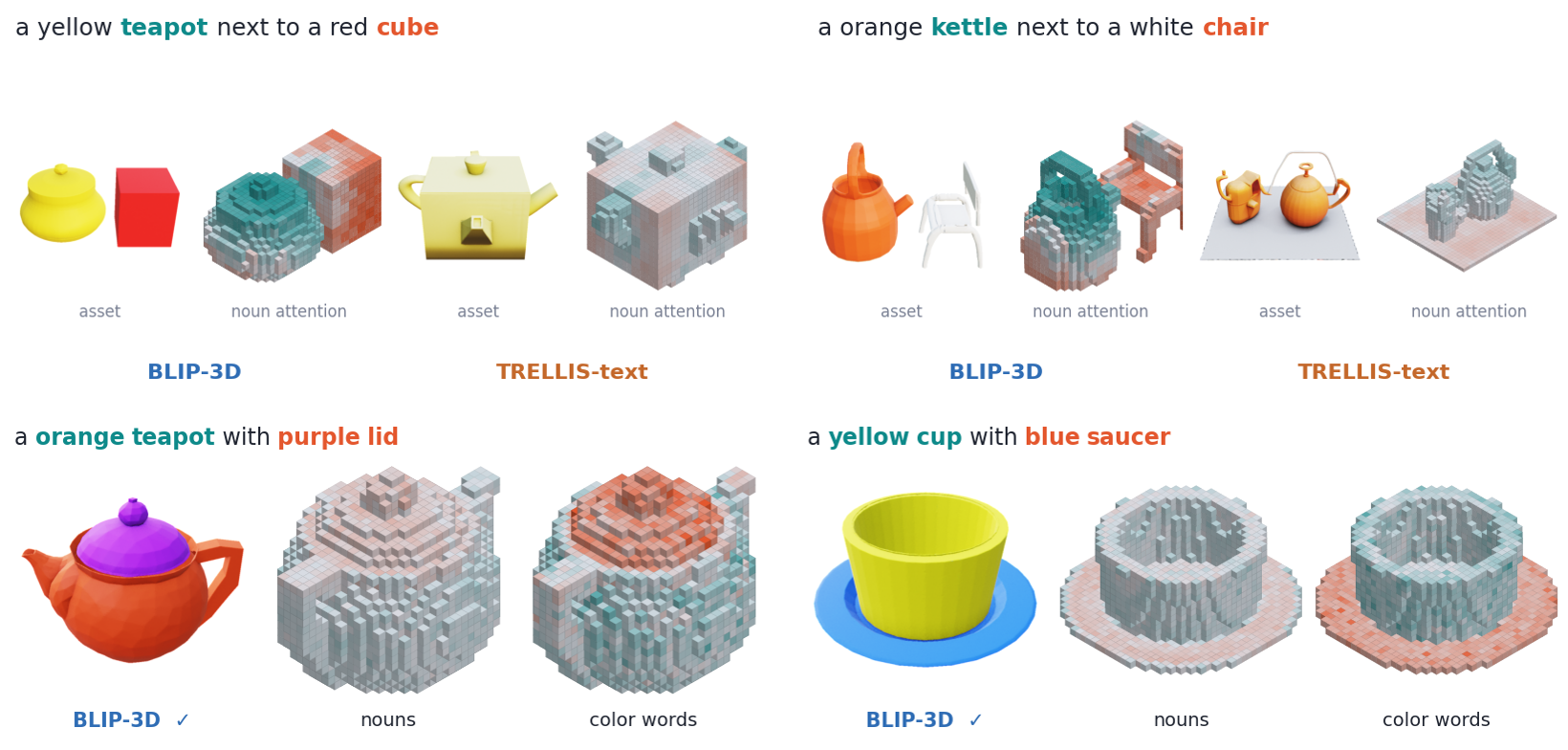}
\caption{\textbf{Text attention in 3D:} BLIP-3D attends to each named object separately (top), and each color word to its own noun's region (bottom). More in Fig.~\ref{app:fig:noun_seg},~\ref{app:fig:part_attention}.}
\label{fig:noun_seg_body}
\end{minipage}
\end{figure}

We measure the use of each of the 360 cross-attention heads per stream, as its output norm, under an object's image and under its caption. Usage under the two inputs is highly correlated (mean $r=.87$). The exceptions are about 15 heads per stream that images use far more and that read mostly DINOv3 tokens; the other heads read both encoders. Switching off the 20 most image-specific heads by attribution patching~\citep{kramár2024atpefficientscalablemethod} confirms this image path (Fig.~\ref{fig:backbone}). At the output, a caption pushes the generator in the direction of its own object's image guidance, specifically enough to identify the object among 64 (Fig.~\ref{app:fig:caption_retrieval}), and it matches the Qwen3-VL part of the image condition rather than the DINOv3 part.
\rqanswer{Yes. The generator divides by encoder, not by task: heads that read Qwen3-VL serve both inputs, and a few image-only heads read DINOv3; switching these off removes about half of the image guidance and a tenth of the text guidance.}

\subsection{Q3: What makes BLIP-3D follow compositional prompts?}
\label{sec:rq_textpath}

One thing we notice about BLIP-3D is that it follows compositional prompts better than the baselines (Table~\ref{tab:binding}, Sec.~\ref{sec:rq_text}). Here we investigate why.

\emph{Objects are separated by attention.} When a prompt names two objects, the structure stream attends to each noun at its own region, and BLIP-3D builds two distinct objects nearly four times as often as TRELLIS-text (Fig.~\ref{fig:noun_seg_body}).

\begin{table}[!htbp]
\centering
\footnotesize
\caption{\textbf{Part--body color binding:} BLIP-3D gets both colors right most often. 40 color-swapped prompt pairs (80 prompts), blind vision-language judge (Claude). \emph{Pair}: both prompts of a pair right. $^\dagger$\,McNemar $p<.01$ against every other model.}
\label{tab:binding}
\setlength{\tabcolsep}{5pt}\renewcommand{\arraystretch}{1.18}%
\resizebox{\ifdim\width>\linewidth\linewidth\else\width\fi}{!}{%
\begin{tabular}{l cc}
\toprule
Model & Both colors$\uparrow$ & Pair$\uparrow$ \\
\midrule
\rowcolor{oursrow} BLIP-3D & \textbf{90\%}$^\dagger$ & \textbf{88\%}$^\dagger$ \\
TRELLIS-text & 58\% & 45\% \\
Z-Image\,$\to$\,TRELLIS.2 & 63\% & 40\% \\
Z-Image\,$\to$\,Hunyuan3D 2.1 & 68\% & 48\% \\
\bottomrule
\end{tabular}}
\end{table}

\emph{Attributes are bound in the tokens.} We pair 40 prompts of the form ``a \emph{color$_1$} \emph{object} with \emph{color$_2$} \emph{part}'' with their color-swapped twins, so that no prior such as dark wheels can pass, and a blind vision-language judge, Claude, names the colors of the part and the body; a second judge, Qwen3.6-27B, agrees on 93\% of the verdicts (Table~\ref{app:tab:binding}, Fig.~\ref{app:fig:part_binding}). The two image-first pipelines fail on largely the same prompts, 20 shared among their 30 and 26 errors, so the error arises in the generated image. Against TRELLIS-text, the difference lies in the tokens: in both models the attention to a color word follows its noun's region (Fig.~\ref{fig:noun_seg_body}), but only in BLIP-3D is the part noun's token bound to its own color. A linear probe reads the part's own color from that token in both models (72\% and 78\%), but also the object's color, wrong for the part, for 28\% of prompts in BLIP-3D against 91\% in TRELLIS-text, whose CLIP token is dominated by the prompt's first color. The generator reads this binding: swapping only the part noun's tokens with the twin prompt's gives the part the object's color for 21\% of prompts, against 6\% without the swap, and swapping them together with the color word for 78\%, against 59\% for the color word alone.
\rqanswer{Its text tokens: the composition is already in them, and the generator reads it. Qwen3-VL binds each attribute to its noun inside the tokens, where CLIP tokens carry the prompt's first color. The generator attends to each noun at its own 3D region, so named objects come out separate; pipelines that generate an image first lose the binding in the image.}

\begin{table}[!htbp]
\centering
\footnotesize
\caption{\textbf{Training data:} \dsynth{} extends text-to-3D to rare concepts. Joint variant, 12k steps on (A) the TRELLIS data, (B) A plus \dobj{}, and (C) B plus \dsynth{}. \emph{Rare}: 100 concepts with at most five real training assets; \emph{common}: blip3d-val200 captions. $^*$/$^\dagger$: paired $p<.05$ against A/B.}
\label{tab:abl_data}
\setlength{\tabcolsep}{5pt}\renewcommand{\arraystretch}{1.18}%
\resizebox{\ifdim\width>\linewidth\linewidth\else\width\fi}{!}{%
\begin{tabular}{l ccc cccc}
\toprule
 & \multicolumn{3}{c}{Rare concepts} & \multicolumn{4}{c}{Common concepts} \\
\cmidrule(lr){2-4}\cmidrule(l){5-8}
Data & ULIP-T & Uni3D-T & CLIP-T & ULIP-T & Uni3D-T & CLIP-T & H-CLIP \\
\midrule
A: TRELLIS data & .129 & .173 & 24.0 & .162 & .267 & 24.0 & \textbf{83.40} \\
B: A + \dobj{} & .134 & .185$^{*}$ & 24.3 & .161 & .268 & \textbf{24.0} & 83.27 \\
\rowcolor{oursrow} C: B + \dsynth{} & \textbf{.150}$^{*\dagger}$ & \textbf{.194}$^{*}$ & \textbf{24.5} & \textbf{.163} & \textbf{.271} & 23.9 & 83.31 \\
\bottomrule
\end{tabular}}
\end{table}

\begin{table}[!htbp]
\centering
\footnotesize
\caption{\textbf{Cascaded vs.\ joint:} the cascade preserves material, text, and multi-view fidelity. blip3d-test200; image and text metrics as in Tables~\ref{tab:image} and~\ref{tab:text}; multi-view: DINOv2 similarity of the opposite side with one and four input views. $^\dagger$\,paired $p<.05$; FID, KD, and FD are computed over the dataset.}
\label{tab:arch}
\setlength{\tabcolsep}{5pt}\renewcommand{\arraystretch}{1.18}%
\resizebox{\ifdim\width>\linewidth\linewidth\else\width\fi}{!}{%
\begin{tabular}{l ccc cccc cc}
\toprule
 & \multicolumn{3}{c}{Image-to-3D} & \multicolumn{4}{c}{Text-to-3D} & \multicolumn{2}{c}{Multi-view-to-3D$\uparrow$} \\
\cmidrule(lr){2-4}\cmidrule(lr){5-8}\cmidrule(l){9-10}
Model & F@0.01$\uparrow$ & LPIPS$\downarrow$ & FID$\downarrow$ & CLIP$\uparrow$ & H-CLIP$\uparrow$ & KD$\downarrow$ & FD$\downarrow$ & 1 view & 4 views \\
\midrule
\rowcolor{oursrow} Cascaded & .654 & \textbf{.165}$^{\dagger}$ & \textbf{81.8} & \textbf{26.03}$^{\dagger}$ & \textbf{85.66}$^{\dagger}$ & \textbf{7.15} & \textbf{11.55} & \textbf{.804}$^{\dagger}$ & \textbf{.858}$^{\dagger}$ \\
Joint & \textbf{.663} & .170 & 85.1 & 25.24 & 85.01 & 12.99 & 12.57 & .777 & .847 \\
\bottomrule
\end{tabular}}
\end{table}

\subsection{Q4: What does each data source contribute?}
\label{sec:rq_data}
We train the joint design, which learns all three streams in one run, on the three nested mixtures of Section~\ref{sec:method} and score text-to-3D on rare and common concepts (Table~\ref{tab:abl_data}); rare concepts have no reference asset, so they are scored by prompt alignment. Both additions help on rare concepts: \dobj{} raises Uni3D-T, and \dsynth{} raises all three alignment scores further, ULIP-T significantly over both A and B.
\rqanswer{Coverage of rare concepts. \dobj{} and \dsynth{} each raise prompt alignment on rare concepts, \dsynth{} on all three scores, while common concepts keep their reference fidelity.}

\subsection{Q5: Does fusing the cascaded DiTs into one DiT help?}
\label{sec:rq_unified}
Native 3D generators run in stages, each conditioned on the previous one; we test whether one DiT that denoises all latents jointly does better. This joint design matches or slightly exceeds the cascade in geometry, while material, text, and the opposite side favor the cascade (Table~\ref{tab:arch}). At equal training steps on blip3d-val200, material again favors the cascade (LPIPS .172 vs.\ .178, $p=.006$). Fusion lets the three latents attend to one another, but the model barely does so: material tokens place 96\% of their attention on material tokens, and masking the other two latents raises the denoising error by at most 7\% (Appendix~\ref{app:sec:rq_unified}).
\rqanswer{No. Fusion matches the cascade in geometry and lowers material, text, and multi-view fidelity, and the joint DiT barely uses its cross-stream attention, so BLIP-3D keeps the cascade.}

\paragraph{Resulting design.} BLIP-3D, evaluated next, follows these findings: both encoders on one generator (Q1--Q3), all data with synthetic assets for text only (Q4), and a cascade (Q5).

%% file: sec_technical_report/05_results.tex
\section{Main Results}
\label{sec:exp}

\subsection{Image-to-3D against the strongest open models}
\label{sec:rq_image}
\begin{table}[!htbp]
\centering
\footnotesize
\caption{\textbf{Image-to-3D against the reference asset:} BLIP-3D is closest to the reference in both geometry and material. blip3d-test200. (a) Geometry ($n=200$); F: F-score~\citep{tatarchenko2019singleview3dreconstructionnetworks}. (b) Material on reference geometry ($n=199$); LPIPS~\citep{zhang2018unreasonableeffectivenessdeepfeatures}, with FID~\citep{heusel2018ganstrainedtimescaleupdate}, CLIP-FID~\citep{kynkäänniemi2023roleimagenetclassesfrechet}, and CMMD~\citep{jayasumana2024rethinkingfidbetterevaluation} over the dataset. Human Pref.: 5 annotators, 50 cases (\%; Appendix~\ref{app:sec:eval}). $^\dagger$\,paired $p<.05$ against the best baseline per column.}
\label{tab:image}
\setlength{\tabcolsep}{5pt}\renewcommand{\arraystretch}{1.18}%
\resizebox{\ifdim\width>\linewidth\linewidth\else\width\fi}{!}{%
\begin{tabular}{l ccccc c ccccccc c}
\toprule
& \multicolumn{5}{c}{(a) Geometry} & & \multicolumn{7}{c}{(b) Material on reference geometry} & Human \\
\cmidrule{2-6}\cmidrule(r){8-14}\cmidrule(l){15-15}
Method & CD$\downarrow$ & F@0.01$\uparrow$ & F@0.05$\uparrow$ & NC$\uparrow$ & HD95$\downarrow$ & & LPIPS$\downarrow$ & CLIP-I$\uparrow$ & PSNR$\uparrow$ & SSIM$\uparrow$ & FID$\downarrow$ & CLIP-FID$\downarrow$ & CMMD$\downarrow$ & Pref.$\uparrow$ \\
\midrule
\rowcolor{oursrow} BLIP-3D & \textbf{.0248}$^{\dagger}$ & \textbf{.654}$^{\dagger}$ & \textbf{.960}$^{\dagger}$ & .746 & \textbf{.0395}$^{\dagger}$ & & \textbf{.165}$^{\dagger}$ & \textbf{.957}$^{\dagger}$ & \textbf{16.04}$^{\dagger}$ & \textbf{.569}$^{\dagger}$ & \textbf{81.8} & \textbf{4.08} & \textbf{.022} & \textbf{60.0} \\
TRELLIS.2 & .0284 & .624 & .948 & .732 & .0466 & & .191 & .948 & 15.18 & .524 & 90.0 & 4.38 & .041 & 18.4 \\
Hunyuan3D 2.1 & .0328 & .584 & .931 & \textbf{.752} & .0540 & & .212 & .949 & 13.88 & .463 & 93.8 & 4.60 & .049 & 21.6 \\
\bottomrule
\end{tabular}}
\end{table}

\begin{figure}[!htbp]
\centering
\includegraphics[width=\textwidth]{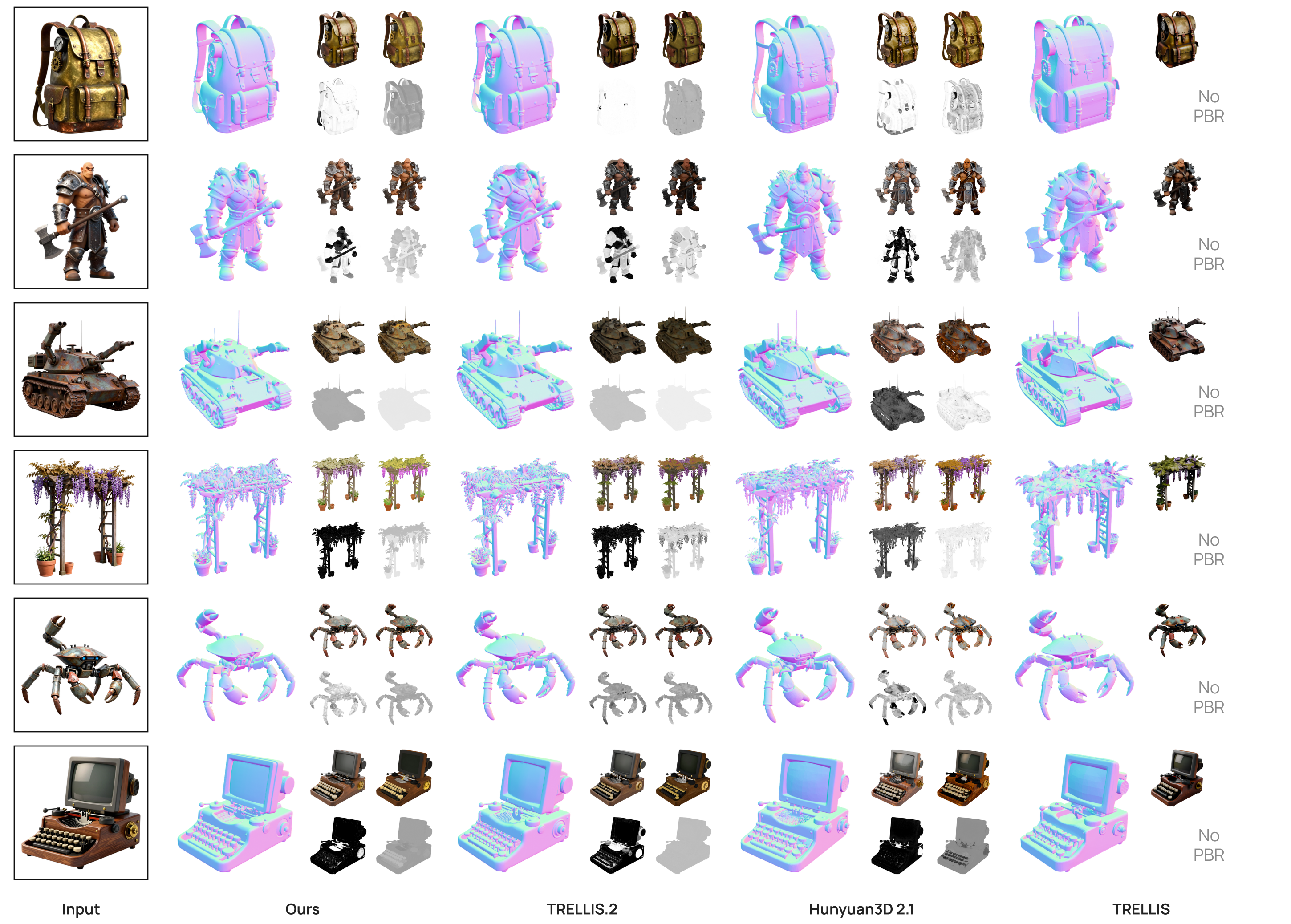}
\caption{\textbf{Image-to-3D on complex assets:} BLIP-3D reproduces intricate structure and separates the PBR channels. Each method receives the boxed input image. For each method we show a large normal map (geometry) and a $2\times2$ grid of the shaded render, base color, metallic, and roughness; TRELLIS outputs no PBR channels. Inputs are text-to-image renders of intricate objects, not benchmark cases. All methods use their released sampler settings and seed 0, and each result is rotated to face the input view.}
\label{fig:image_examples}
\end{figure}

In geometry, BLIP-3D significantly improves Chamfer distance, F-score, and HD95 over the best baseline (Table~\ref{tab:image}). Its largest margin is in material: on reference geometry, it lowers LPIPS from .191 to .165 and leads all seven metrics (Figure~\ref{fig:image_examples}). Annotators prefer it in 60\% of comparisons.

\subsection{Text-to-3D without an intermediate image}
\label{sec:rq_text}
\begin{table}[!htbp]
\centering
\footnotesize
\caption{\textbf{Text-to-3D:} BLIP-3D produces the assets closest to the reference objects. blip3d-test200 ($n=200$). CLIP-T~\citep{radford2021learningtransferablevisualmodels}, ULIP-T~\citep{xue2024ulip2scalablemultimodalpretraining}, Uni3D-T~\citep{zhou2023uni3dexploringunified3d}; H-CLIP~\citep{cen2026textimageconditioned3dgeneration}; KD-DINOv2~\citep{binkowski2021demystifyingmmdgans,oquab2024dinov2learningrobustvisual,stein2023exposingflawsgenerativemodel} ($\times100$) and FD-point~\citep{nichol2022pointegenerating3dpoint}; Human Pref.: 5 annotators, 50 cases (\%; Appendix~\ref{app:sec:eval}). Bold: best per group. $^\dagger$\,paired $p<.05$ vs.\ every single-stage baseline. $^*$\,$n=198$. $^\ddagger$\,TRELLIS-text-XL second stage.}
\label{tab:text}
\setlength{\tabcolsep}{5pt}\renewcommand{\arraystretch}{1.18}%
\resizebox{\ifdim\width>\linewidth\linewidth\else\width\fi}{!}{%
\begin{tabular}{l ccc ccc c}
\toprule
& \multicolumn{3}{c}{Prompt alignment$\uparrow$} & \multicolumn{3}{c}{Reference fidelity} & Human \\
\cmidrule(lr){2-4}\cmidrule(lr){5-7}\cmidrule(l){8-8}
Model & CLIP & ULIP & Uni3D & H-CLIP$\uparrow$ & KD$\downarrow$ & FD$\downarrow$ & Pref.$\uparrow$ \\
\midrule
\multicolumn{8}{l}{\emph{Single-stage: text $\to$ 3D}} \\
\rowcolor{oursrow} BLIP-3D & \textbf{26.03} & .167 & \textbf{.286} & \textbf{85.66}$^{\dagger}$ & \textbf{7.15}$^{\dagger}$ & \textbf{11.55}$^{\dagger}$ & \textbf{66.8} \\
TRELLIS-text-XL & 25.65 & \textbf{.175} & .283 & 84.29 & 16.04 & 15.16 & 14.4 \\
TIGON$^{*}$ & 25.76 & .170 & .281 & 84.58 & 12.40 & 14.70 & 14.4 \\
ShapeLLM-Omni$^{\ddagger}$ & 24.19 & .155 & .256 & 83.46 & 25.47 & 15.44 & 4.4 \\
\midrule
\multicolumn{8}{l}{\emph{Two-stage pipelines: text $\to$ image $\to$ 3D}} \\
Z-Image\,$\to$\,TRELLIS.2 & \textbf{26.94} & \textbf{.178} & \textbf{.286} & \textbf{85.40} & 10.22 & \textbf{13.11} & --- \\
Z-Image\,$\to$\,Hunyuan3D 2.1 & 26.54 & .169 & .280 & 85.14 & \textbf{9.23} & 20.78 & --- \\
\bottomrule
\end{tabular}}
\end{table}

\begin{figure}[!htbp]
\centering
\includegraphics[width=.85\textwidth]{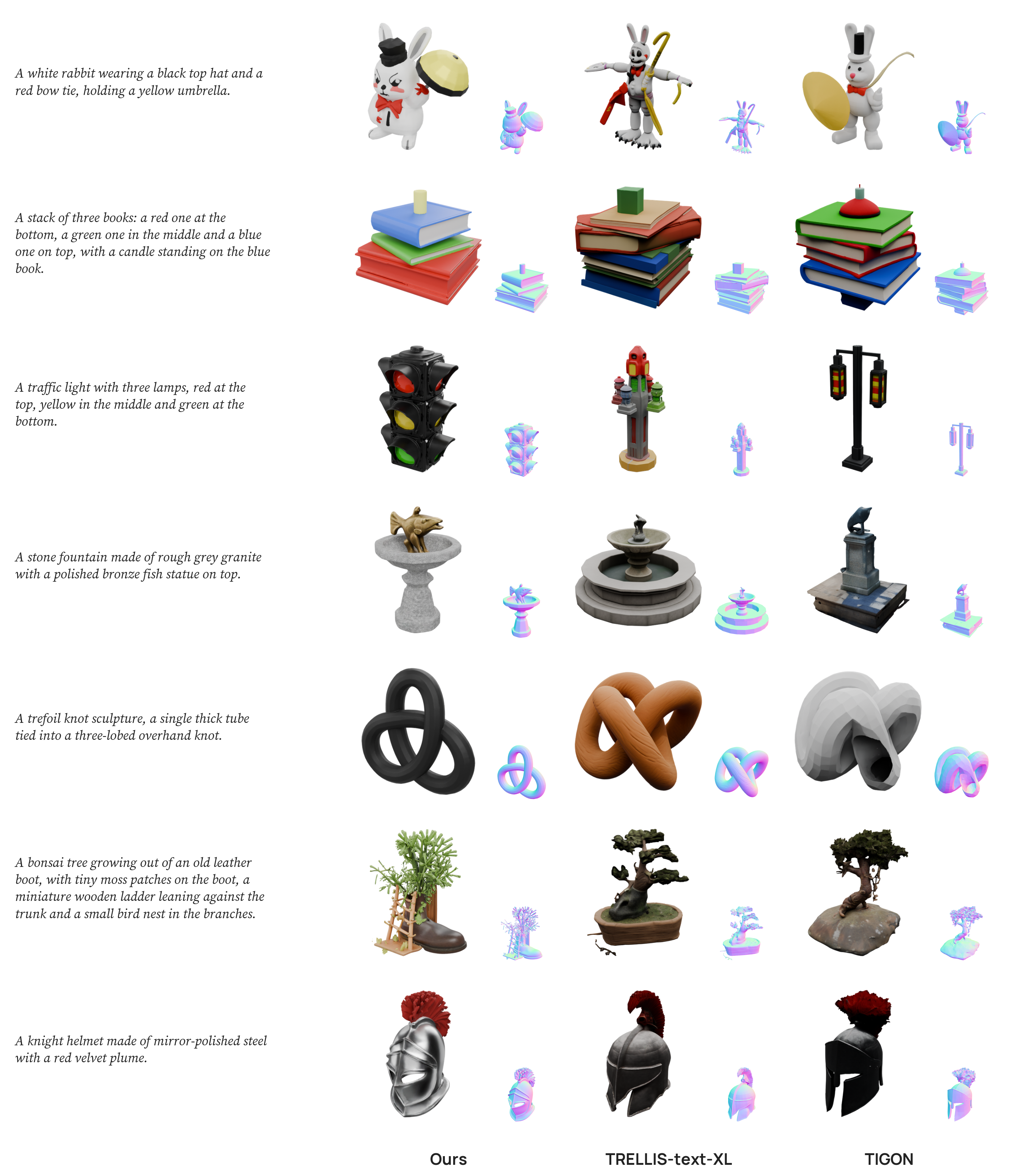}
\caption{\textbf{Text-to-3D on compositional prompts:} BLIP-3D binds colors, counts, and parts to the correct components. Each method receives the prompt on the left; we show the shaded render with the normal map inset (seed 0 for every method). Examples include the book order, the traffic-light colors, the tree growing out of the boot, and the bronze fish on a rough granite basin.}
\label{fig:text_examples}
\end{figure}

Among single-stage models, BLIP-3D leads all three reference-fidelity metrics, with significantly higher H-CLIP, and annotators prefer it in 67\% of choices (Table~\ref{tab:text}). Two-stage pipelines, which first generate an image, have the highest CLIP-T, owing to the scale of 2D pretraining; BLIP-3D matches them in H-CLIP and Uni3D-T, has lower KD and FD, and binds colors to the right parts more often (Table~\ref{tab:binding}). On prompts written before generation (Figure~\ref{fig:text_examples}), BLIP-3D follows the book order, the traffic-light colors, and a tree growing from a boot.

\subsection{Additional views and the opposite side}
\label{sec:rq_mv}
\begin{table}[!htbp]
\centering
\footnotesize
\caption{\textbf{Multi-view conditioning:} additional views recover the opposite side. DINOv2~\citep{oquab2024dinov2learningrobustvisual} and CLIP similarity to the reference; $\Delta$ (win rate) vs.\ one image; $^\dagger$\,$p<.05$ vs.\ one image and TRELLIS.}
\label{tab:multiview}
\setlength{\tabcolsep}{5pt}\renewcommand{\arraystretch}{1.18}%
\resizebox{\ifdim\width>\linewidth\linewidth\else\width\fi}{!}{%
\begin{tabular}{l l cc c}
\toprule
Model & Input & DINOv2$\uparrow$ & CLIP$\uparrow$ & $\Delta$ DINOv2 (win) \\
\midrule
\rowcolor{oursrow} BLIP-3D & 1 image & .804 & .865 & --- \\
\rowcolor{oursrow} BLIP-3D & 4 views & \textbf{.858}$^\dagger$ & \textbf{.888} & +.054 (76\%) \\
TRELLIS & 4 views & .841 & \textbf{.888} & --- \\
\midrule
\textcolor{refgray}{\emph{Decoded reference}} & & \textcolor{refgray}{.903} & \textcolor{refgray}{.917} & \\
\bottomrule
\end{tabular}}
\end{table}
\begin{figure}[!htbp]
\centering
\includegraphics[width=.8\textwidth]{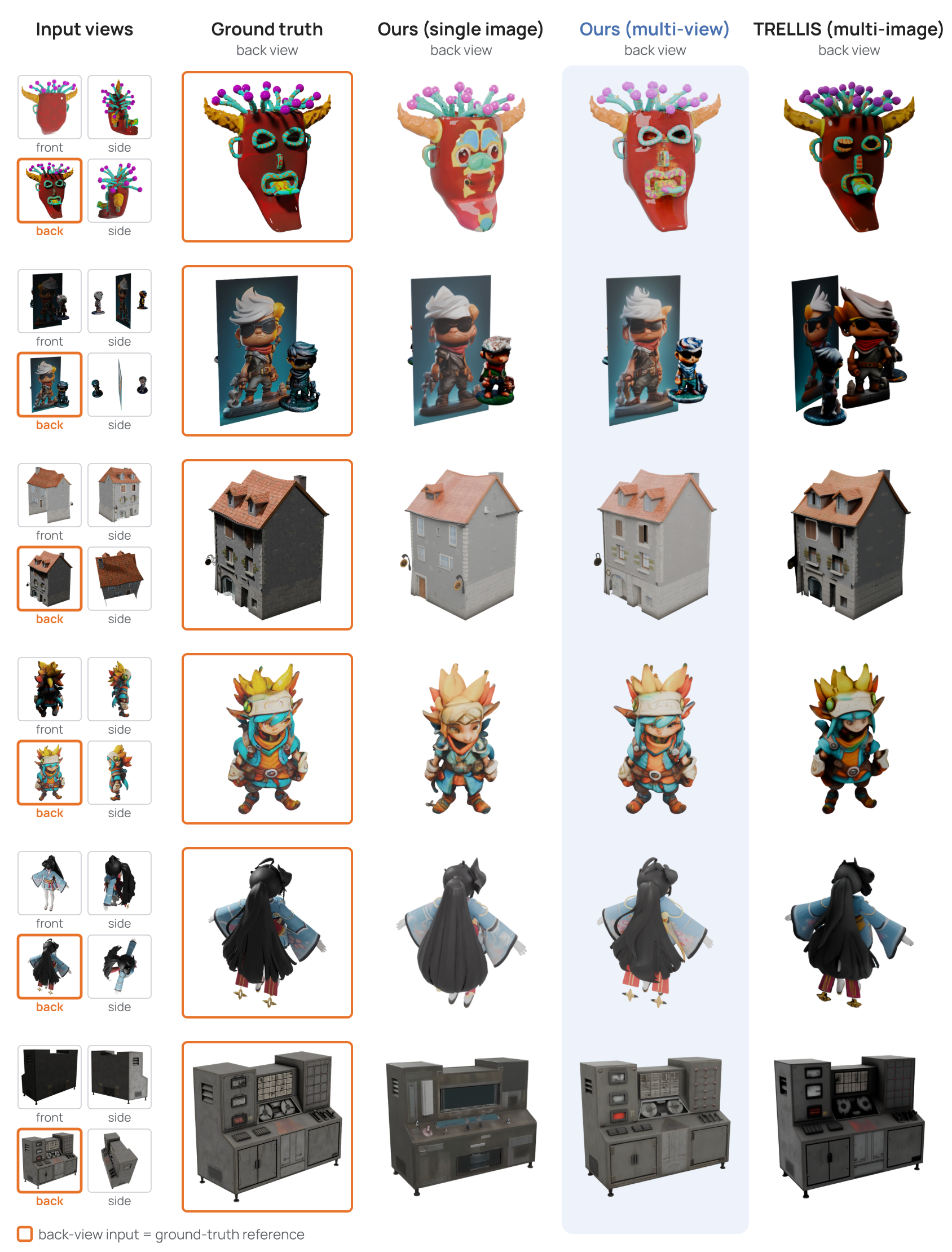}
\caption{\textbf{Multi-view examples:} with four views, the model follows the back of the object instead of inventing one. Left: the four input views; the outlined back view is both an input and the ground-truth reference. All outputs are rendered from the back camera; TRELLIS multi-image is shown for reference. Objects are held out and selected for front--back asymmetry.}
\label{fig:multiview}
\end{figure}

Consolidating four unposed views into one asset, BLIP-3D raises the DINOv2 similarity of the opposite side, itself an input, from .804 to .858, above the training-free fusion of TRELLIS; three views that omit that side still reach .842 (Table~\ref{tab:multiview}; Fig.~\ref{fig:multiview}; Appendix~\ref{app:sec:results}). The views also improve the whole asset: on blip3d-val200, F@0.01 rises from .658 to .754 and LPIPS falls from .171 to .149 (Table~\ref{tab:abl_cond}).

%% file: sec_technical_report/07_downstream.tex
\section{Downstream: Simulation-Ready Assets}
\label{sec:downstream}
Generated assets are most useful when they can be dropped into an interactive environment. We connect BLIP-3D to MolmoSpaces~\citep{kim2026molmospaceslargescaleopenecosystem}, an open household simulation ecosystem, through its MuJoCo backend, with a short conversion pipeline. Each generated GLB is rotated from glTF's $y$-up to MuJoCo's $z$-up frame and scaled to the footprint of the object it replaces. A collision model is built by convex decomposition (CoACD~\citep{wei2022approximateconvexdecomposition3d}, at most 12 hulls, friction 0.9), and mass follows either a per-object value or a density of 400\,kg/m$^3$, with inertia computed from the hulls. The asset is then written as MJCF and swapped into the scene at the original object's footprint. The visual GLB keeps its PBR materials, so the same scene can be simulated in MuJoCo and path-traced in Blender Cycles.

\begin{figure}[!htbp]
\centering
\setlength{\tabcolsep}{1pt}
\begin{tabular}{cccc}
{\footnotesize original} & {\footnotesize brushed steel} & {\footnotesize farmhouse} & {\footnotesize matte black} \\
\includegraphics[width=.244\textwidth]{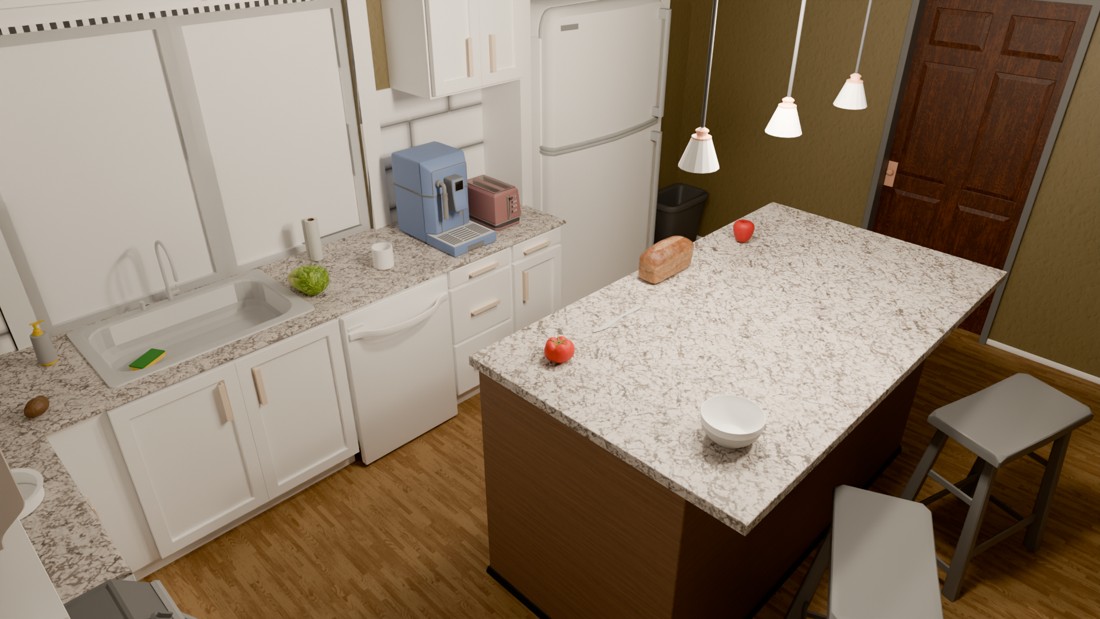} &
\includegraphics[width=.244\textwidth]{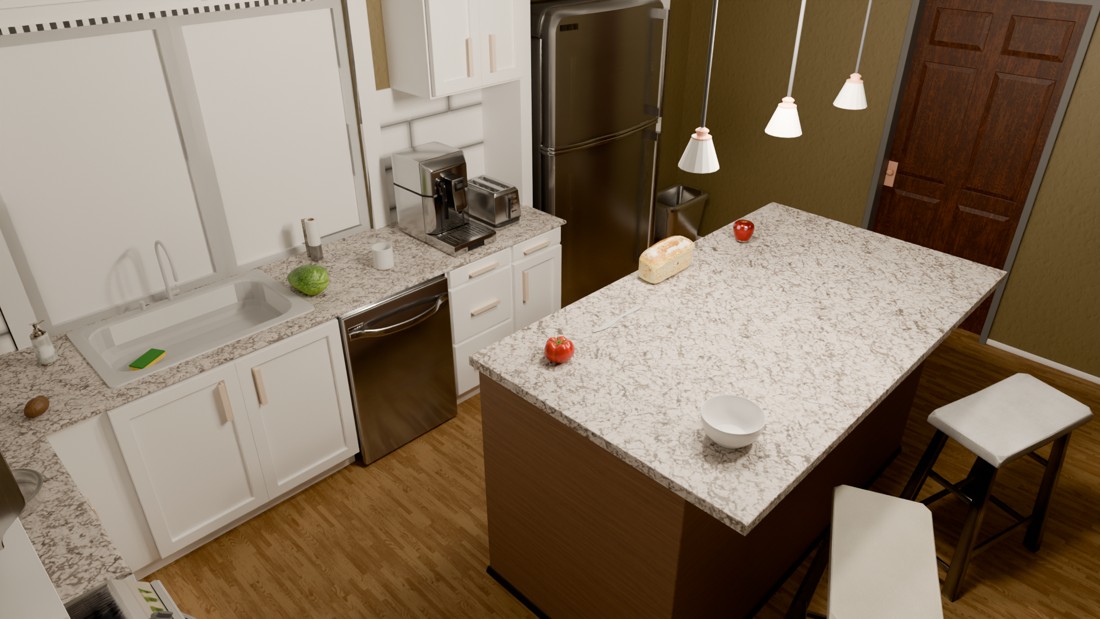} &
\includegraphics[width=.244\textwidth]{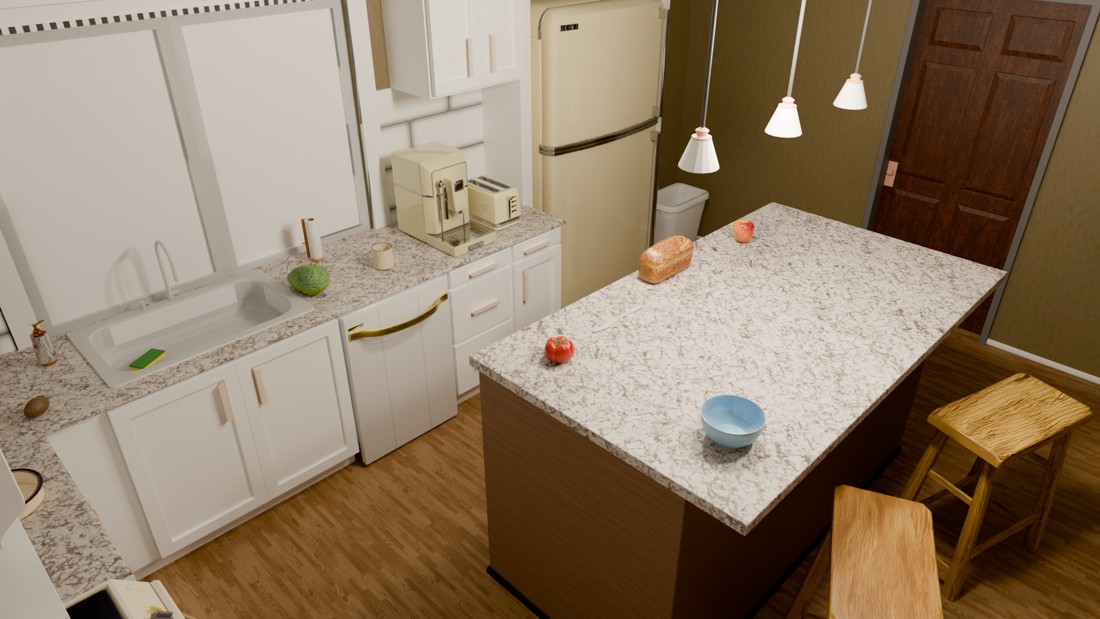} &
\includegraphics[width=.244\textwidth]{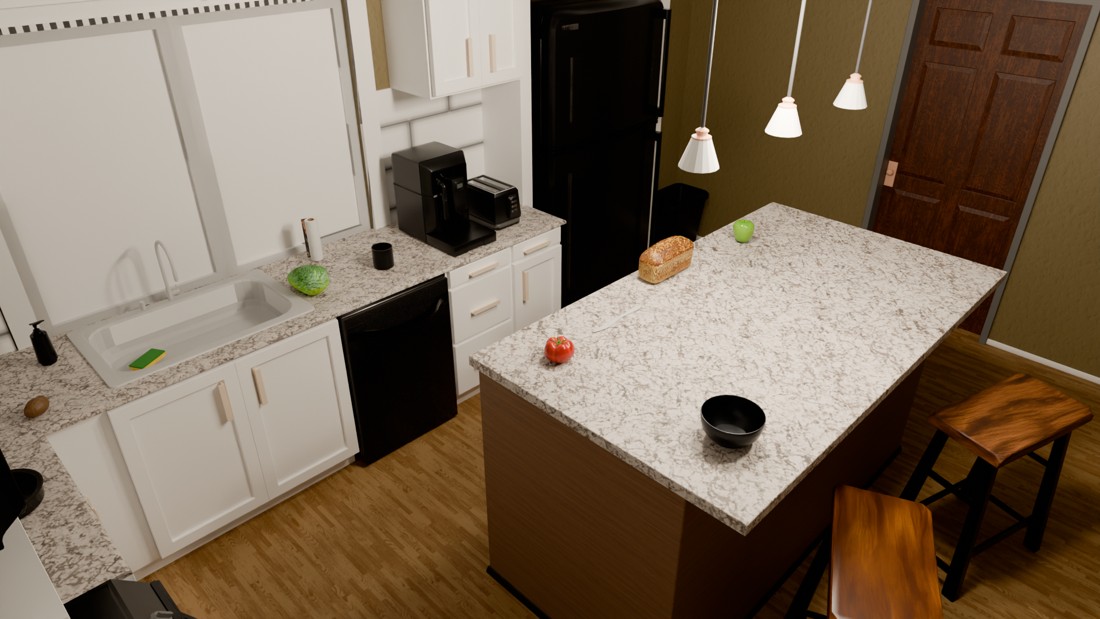} \\
[1pt]
\includegraphics[width=.244\textwidth]{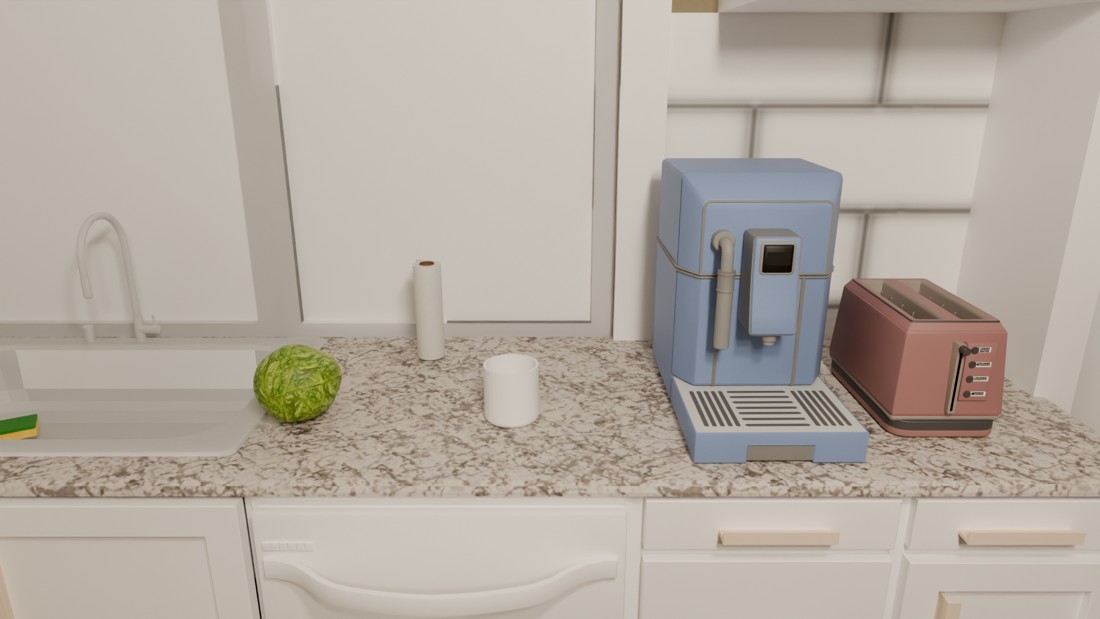} &
\includegraphics[width=.244\textwidth]{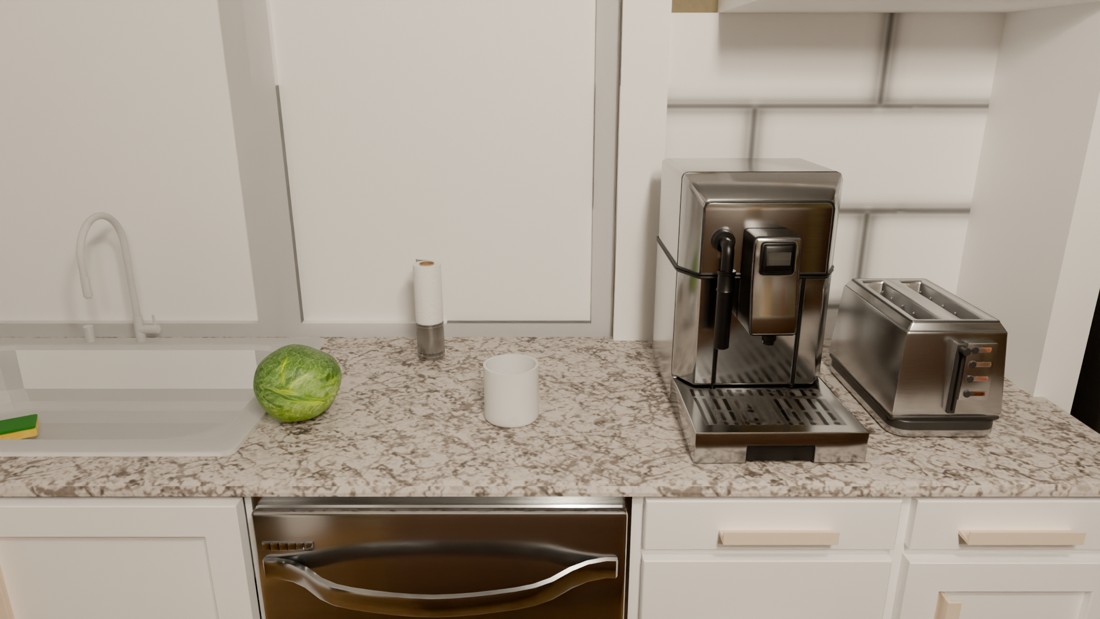} &
\includegraphics[width=.244\textwidth]{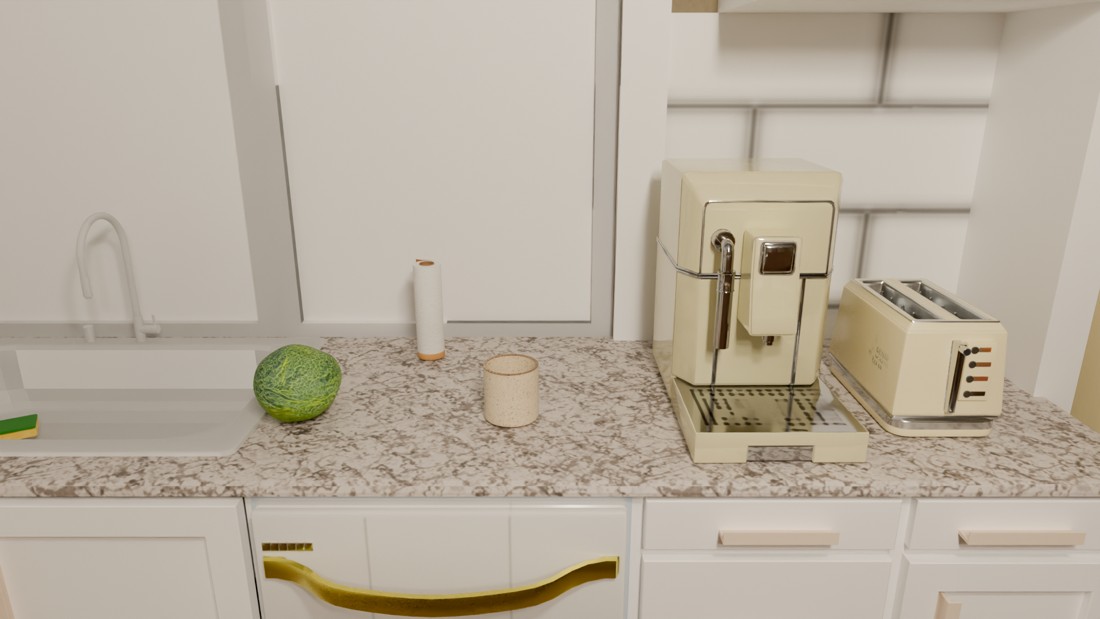} &
\includegraphics[width=.244\textwidth]{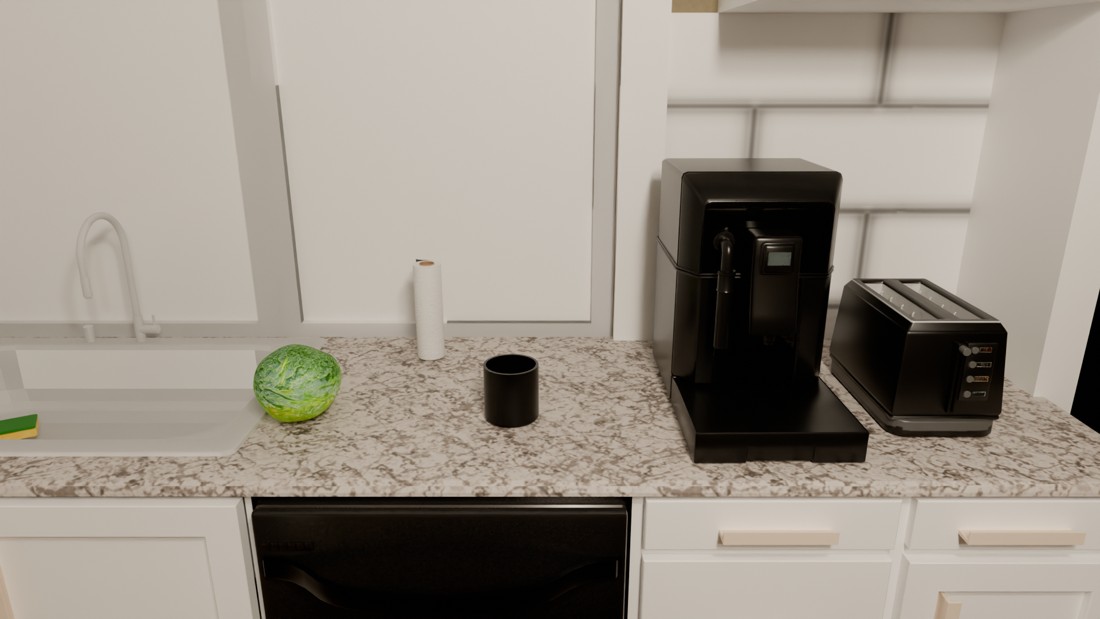} \\
[3pt]
{\footnotesize grasp, original assets} & {\footnotesize grasp, BLIP-3D assets} & {\footnotesize carry, original assets} & {\footnotesize carry, BLIP-3D assets} \\
\includegraphics[width=.244\textwidth]{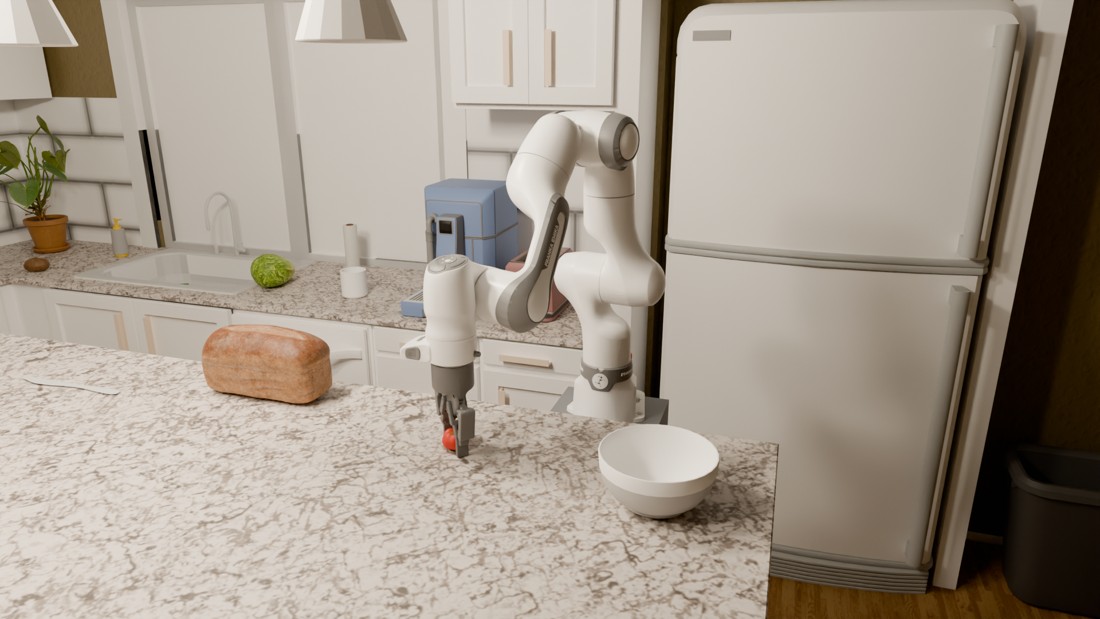} &
\includegraphics[width=.244\textwidth]{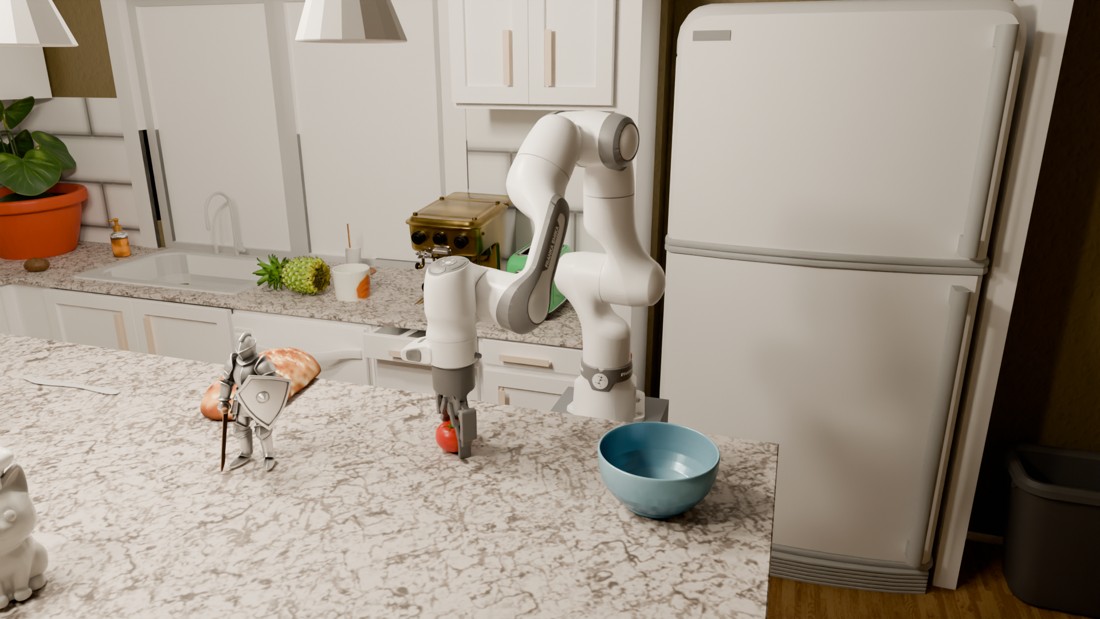} &
\includegraphics[width=.244\textwidth]{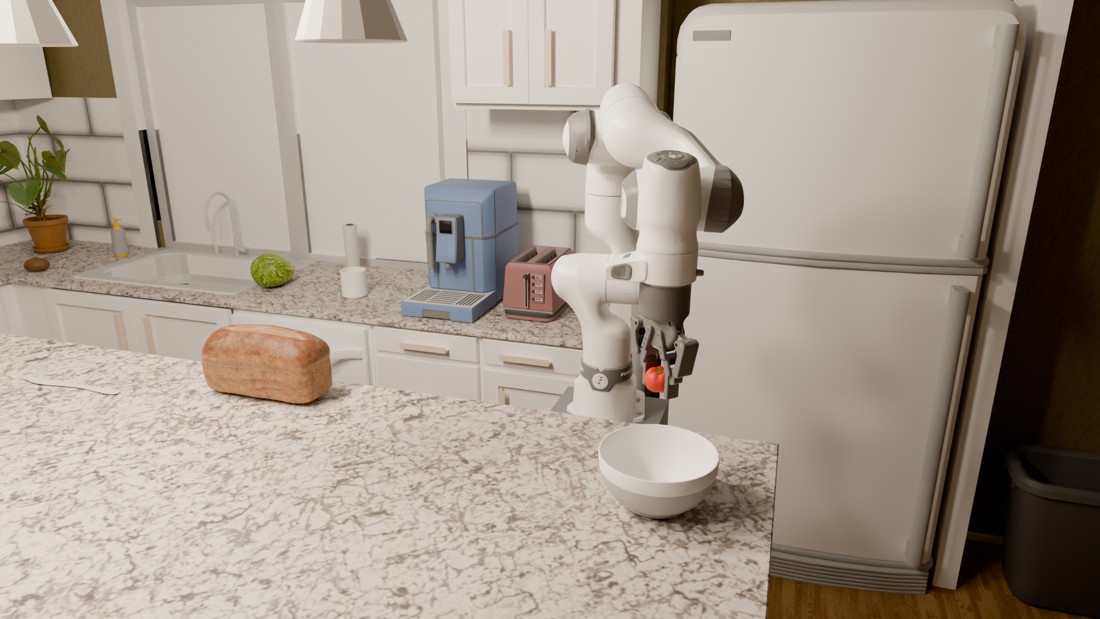} &
\includegraphics[width=.244\textwidth]{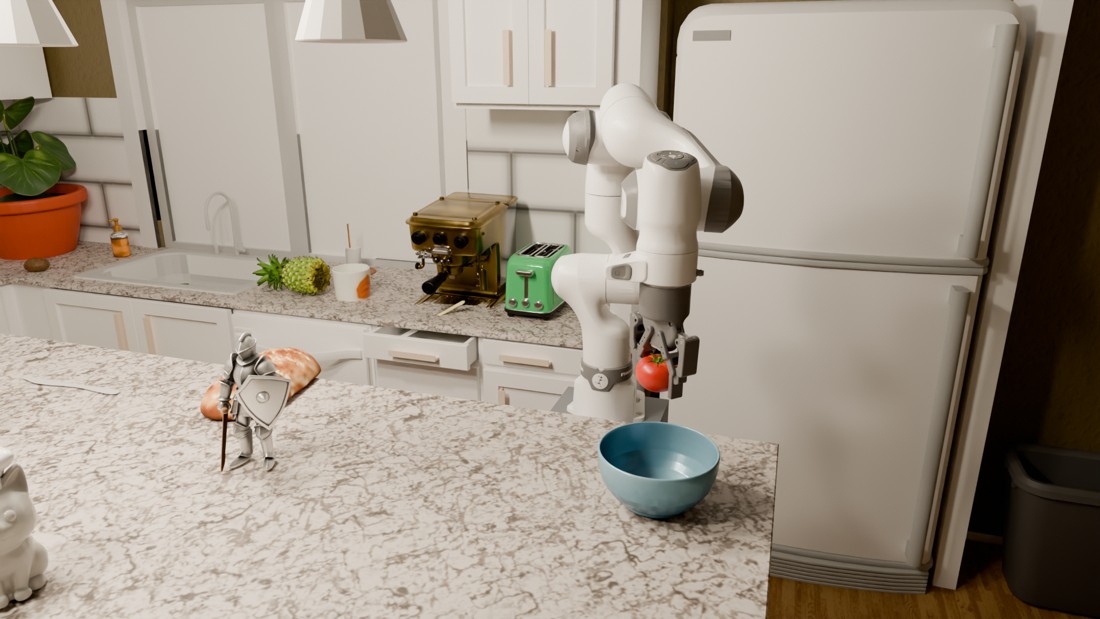} \\
\end{tabular}
\caption{\textbf{BLIP-3D in a MolmoSpaces scene:} generated materials and objects drop into simulation without changing its physics. Top two rows: the FloorPlan1 kitchen and a close-up of its counter, retextured in three styles; BLIP-3D generates new PBR materials on each object's original mesh from a style-edited image, so geometry and physics are unchanged. Bottom row: the same scripted pick-and-place with the original assets and with BLIP-3D assets generated from images; contacts and object motion are simulated in MuJoCo. All frames are path-traced with Blender Cycles.}
\label{fig:downstream}
\end{figure}

\paragraph{Retexturing a scene.} BLIP-3D can restyle an existing simulation scene without touching its physics. Each of 31 objects in the MolmoSpaces FloorPlan1 kitchen is rendered from the front, the render is edited to a target finish (brushed steel, farmhouse, matte black) by an image-editing model instructed to change materials only, and BLIP-3D's material stream generates PBR attributes (base color, metallic, roughness) for the object's \emph{original} mesh from the edited image; the result is baked onto a fresh UV unwrap of the original triangles. Geometry, collision models, and the scene layout therefore stay exactly as they were, while every object's appearance follows the requested style (Figure~\ref{fig:downstream}, top two rows).

\paragraph{Generated objects under physics.} Generated assets are also physically usable. A Franka FR3 arm with a Robotiq 2F-85 gripper picks a tomato from the kitchen island and places it into a bowl, once with the original iTHOR assets and once with BLIP-3D assets generated from images (tomato, bowl, and 17 further objects in the scene), following the same scripted joint trajectory (top-down approach, inverse kinematics to joint targets). After the first frame everything is plain MuJoCo physics, and the object is held only by finger contact. With the generated assets the tomato is lifted by 19.7\,cm and lands 0.3\,cm from the bowl center (Figure~\ref{fig:downstream}, bottom row).

\begin{figure}[!htbp]
\centering
\setlength{\tabcolsep}{1pt}
\begin{tabular}{cc}
\includegraphics[width=.492\textwidth]{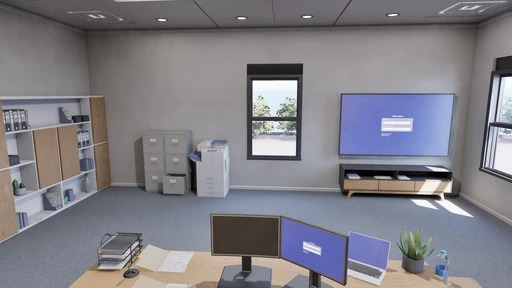} &
\includegraphics[width=.492\textwidth]{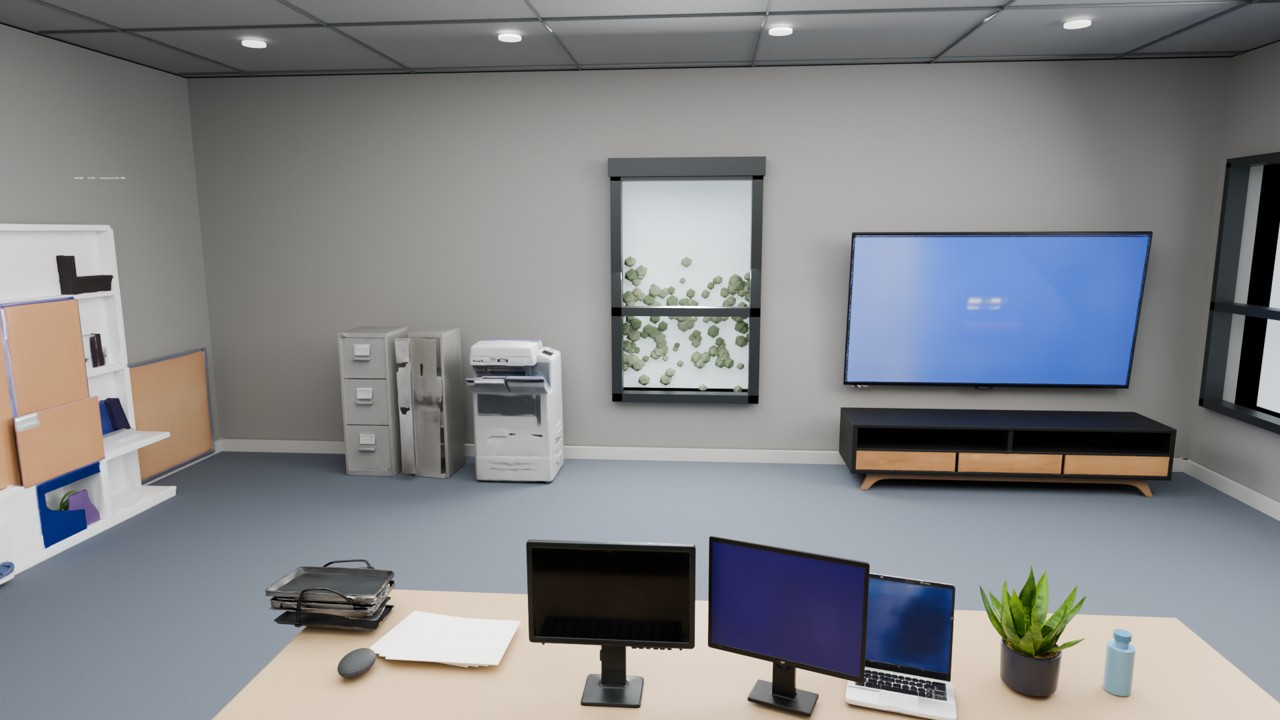} \\
{\footnotesize reference photo} & {\footnotesize scene rebuilt by the agent with BLIP-3D assets} \\
\end{tabular}\\[2pt]
\begin{tabular}{cccccccc}
\includegraphics[width=.118\textwidth]{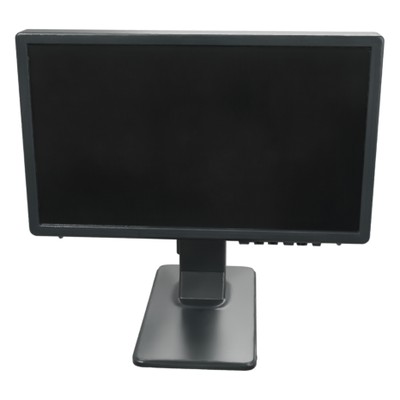} &
\includegraphics[width=.118\textwidth]{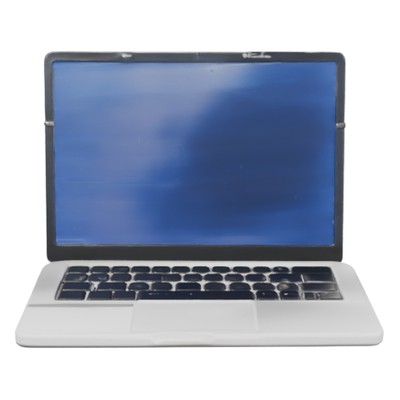} &
\includegraphics[width=.118\textwidth]{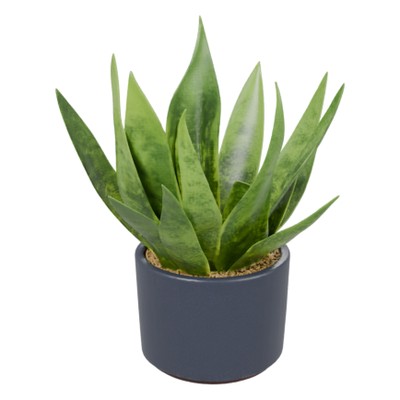} &
\includegraphics[width=.118\textwidth]{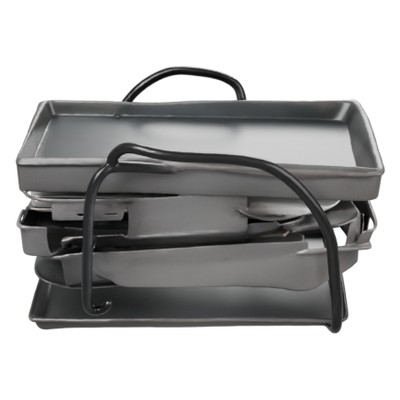} &
\includegraphics[width=.118\textwidth]{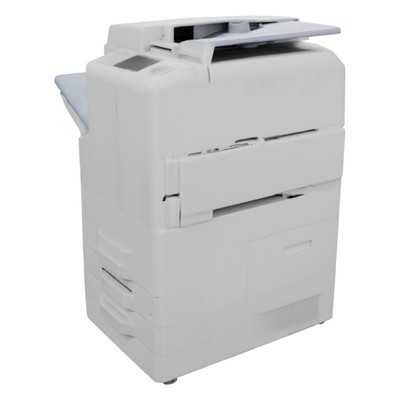} &
\includegraphics[width=.118\textwidth]{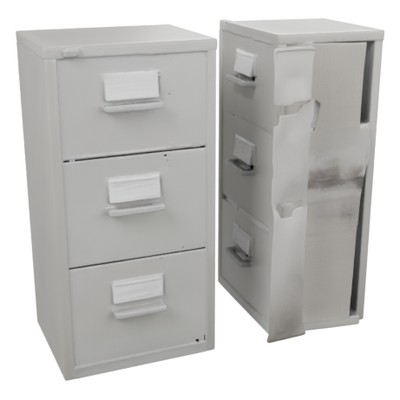} &
\includegraphics[width=.118\textwidth]{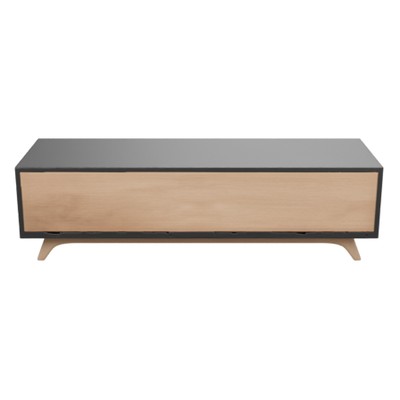} &
\includegraphics[width=.118\textwidth]{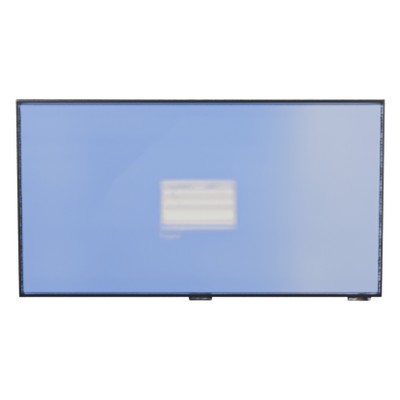} \\
\end{tabular}
\caption{\textbf{Image-to-scene agent:} BLIP-3D serves as the asset backend that rebuilds a room from one photo. Top: a reference photo and the Blender scene rebuilt from it by LEGO-Anything, with every object generated by BLIP-3D from a crop of the photo. Bottom: individual generated assets.}
\label{fig:lego}
\end{figure}

\paragraph{Rebuilding a scene from one photo.} BLIP-3D can also serve as the asset generator of an agent that reconstructs whole scenes. We plug it into LEGO-Anything, an image-to-scene agent that rebuilds a room in Blender from a single reference photo: for each object it crops the photo, redraws the crop as a clean single-object image with FLUX.2, removes the background with RMBG-2.0, and calls BLIP-3D image-to-3D in place of the default TRELLIS.2 backend; the agent then places, scales, and checks the assets. On the office scene of Figure~\ref{fig:lego} the run completes validation after 69 agent steps with 10 generated objects. Because these crops come from in-the-wild photos rather than training renders, we resize each condition image to the $1024^2$ training resolution, so that it yields the same number of Qwen3-VL tokens as in training.

%% file: sec_technical_report/08_related.tex
\section{Related Work}
\paragraph{Native 3D generation.} Native generators train diffusion transformers on point clouds, latent sets, or structured latents~\citep{nichol2022pointegenerating3dpoint,jun2023shapegeneratingconditional3d,zhang20233dshape2vecset3dshaperepresentation,wu2024direct3dscalableimageto3dgeneration,zhang2024claycontrollablelargescalegenerative,li2025triposghighfidelity3dshape,li2025step1x3dhighfidelitycontrollablegeneration} and lead open image-to-3D~\citep{zhao2026hunyuan3d20scalingdiffusion,hunyuan3d2025hunyuan3d21imageshighfidelity}. TRELLIS introduced structured latents on sparse voxels~\citep{xiang2025structured3dlatentsscalable}, and TRELLIS.2 generates structure, geometry, and PBR material in three stages~\citep{xiang2025nativecompactstructuredlatents}; BLIP-3D adopts this representation. Text-to-3D trains a separate CLIP-conditioned model~\citep{xiang2025structured3dlatentsscalable}, goes through an image~\citep{yang2025hunyuan3d10unifiedframework,li2023instant3dfasttextto3dsparseview}, conditions on both~\citep{cen2026textimageconditioned3dgeneration}, or emits 3D tokens~\citep{wang2024llamameshunifying3dmesh,ye2025shapellmomninativemultimodalllm}; Buffalo adds understanding and editing~\citep{ye2026hunyuan3dbuffalo10unifiedmultimodal}; multi-view input uses reconstruction~\citep{tang2024lgmlargemultiviewgaussian,zhang2024gslrmlargereconstructionmodel,wang2023pflrmposefreelargereconstruction} or fusion at sampling~\citep{xiang2025structured3dlatentsscalable}.

\paragraph{Conditions, data, and evaluation.} Large language encoders improve prompt fidelity in text-to-image generation~\citep{saharia2022photorealistictexttoimagediffusionmodels,pan2024kosmosggeneratingimagescontext,pan2025transfermodalitiesmetaqueries,chen2025blip3ofamilyfullyopen,wu2025qwenimagetechnicalreport}; 3D generators mostly use CLIP or DINO image features~\citep{xiang2025structured3dlatentsscalable,xiang2025nativecompactstructuredlatents,zhao2026hunyuan3d20scalingdiffusion}. We read cross-attention by what heads write~\citep{kobayashi2020attentionweightanalyzingtransformers,kramár2024atpefficientscalablemethod} and test attribute binding~\citep{NEURIPS2023_f8ad010c} in 3D. Open 3D data comes from Objaverse(-XL)~\citep{deitke2022objaverseuniverseannotated3d,deitke2023objaversexluniverse10m3d}, curated sets~\citep{collins2022abodatasetbenchmarksrealworld,khanna2023habitatsyntheticscenesdataset,stojanov2021usingshapecategorizelowshot,zhang2025texverseuniverse3dobjects}, aesthetic filtering~\citep{schuhmann2022laion5bopenlargescaledataset}, and VLM captions~\citep{luo2023scalable3dcaptioningpretrained}. Prompt-only scores~\citep{radford2021learningtransferablevisualmodels,hessel2022clipscorereferencefreeevaluationmetric,xue2024ulip2scalablemultimodalpretraining,zhou2023uni3dexploringunified3d,hunyuan3d2026hy3dbenchgeneration3dassets,wu2024gpt4visionhumanalignedevaluatortextto3d,he2024t3benchbenchmarkingcurrentprogress} complement reference-based ones~\citep{zhang2018unreasonableeffectivenessdeepfeatures,binkowski2021demystifyingmmdgans,nichol2022pointegenerating3dpoint,stein2023exposingflawsgenerativemodel}.

%% file: sec_technical_report/10_conclusion.tex
\section{Conclusion}
With our study and datasets \dobj{} and \dsynth{}, we train BLIP-3D, an open generator for text, images, or several views that leads open baselines, most clearly in materials. We release weights, data, benchmark, and code.

%% file: sec_technical_report/A_appendix.tex
\section{Details of the Model}
\label{app:sec:model}
\paragraph{Model.} Each stream network is a 30-block DiT of width 1536 with 12 heads, MLP ratio 5.33, rotary position embeddings, and QK RMS normalization, about 1.29B parameters (1.32B with its connector); the joint model, with the three streams, their connectors, and the coupling layers, has 3.96B trainable parameters. The structure stream denoises a $16^3\times8$ latent that decodes to a $64^3$ occupancy grid; geometry and material are 32-channel structured latents at resolution 512, capped at 8,192 tokens. Each stream has its own two-block connector (27.3M parameters). DINOv3 ViT-L/16 produces 1,029 tokens per view at $512^2$; Qwen3-VL produces up to 1,024 tokens for a single image and 256 per view for multi-view input, plus the prompt tokens for text.

\subsection{Joint variant}
\label{app:sec:fused}
\begin{figure}[!htbp]
\centering
\includegraphics[width=\textwidth]{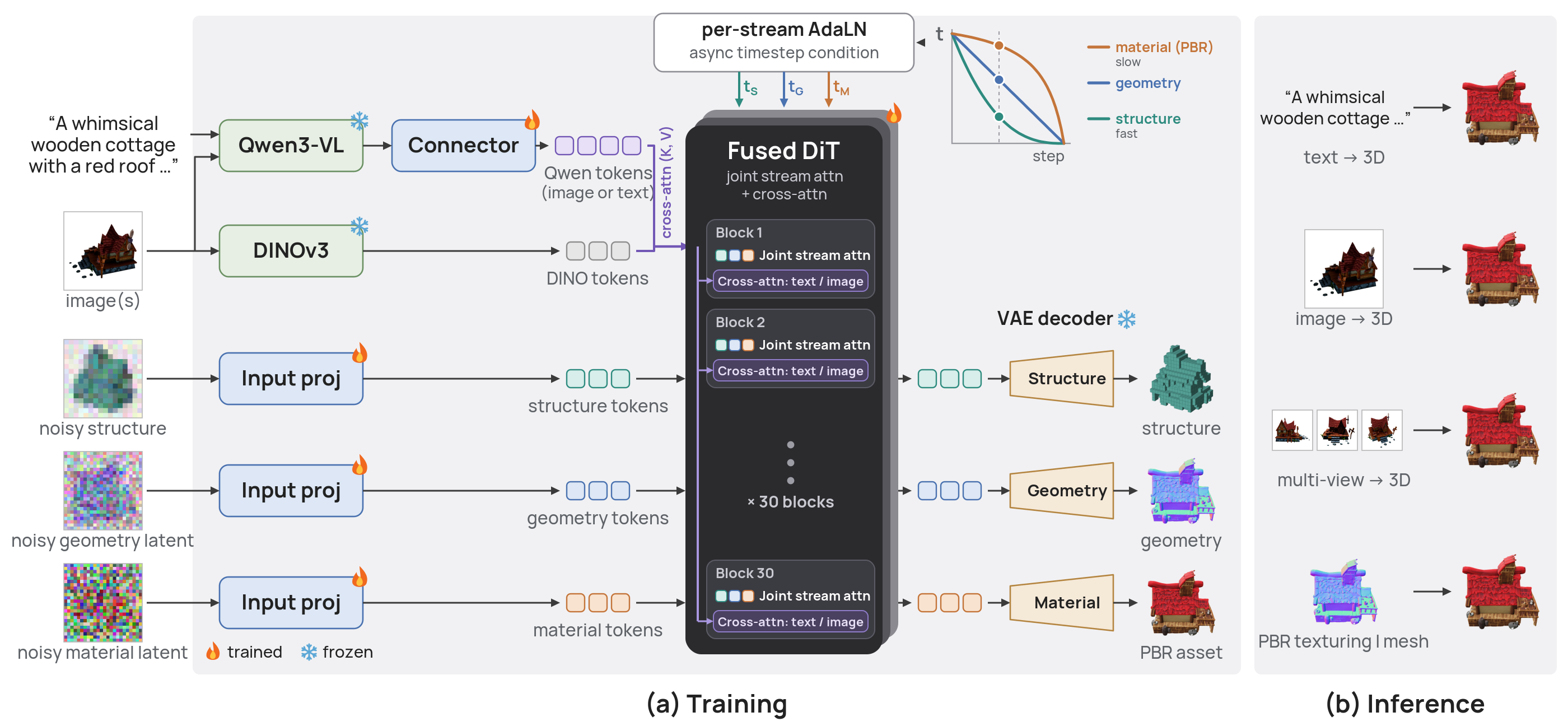}
\caption{\textbf{Joint variant:} one DiT with joint stream attention replaces the three cascaded streams. (a) Training: frozen Qwen3-VL and DINOv3 encoders supply condition tokens, which every one of the 30 DiT blocks reads through its own cross-attention layer, after a joint stream attention over the tokens of all three streams. Per-stream AdaLN injects each stream's own timestep ($t_S \le t_G \le t_M$); all three latents are denoised in the same pass, unlike the cascade of Figure~\ref{fig:architecture}. The frozen VAE decoders turn the clean latents into the asset. (b) Inference: the same weights serve text, single-image, and multi-view input, and can texture a given mesh.}
\label{app:fig:unified_arch}
\end{figure}

\paragraph{Architecture.} The joint variant predicts the flow-matching velocities of all three latents with a single network $f_\theta$,
\begin{equation}
(v_S, v_G, v_M) = f_\theta\big(x_S^{t_S}, x_G^{t_G}, x_M^{t_M};\, t_S, t_G, t_M,\, h(c)\big),
\label{app:eq:unified}
\end{equation}
where $x_j^{t_j}$ is stream $j$ at its own noise level $t_j$. It fuses the three stream networks into one DiT (Figure~\ref{app:fig:unified_arch}). Each block of the DiT keeps stream-specific projections, feed-forward layers, and AdaLN modulation. The AdaLN of stream $j$ is driven by that stream's own timestep $t_j$, which is how the asynchronous schedule below enters the network; zero-initialized mixers additionally expose the geometry stream to $t_M$ and the material stream to $t_G$. Self-attention, however, is joint (\emph{joint stream attention}): the queries of the geometry and material streams attend over the keys of all three streams in a single softmax, and the structure stream reads the other two through a separate zero-initialized gated term, which is trained on the lag examples below and is inactive when the structure is sampled first. The condition enters separately, through a cross-attention layer in every block in which each stream's tokens attend to the condition tokens $h(c)$ as keys and values. The model has 3.88B DiT parameters (about 1.29B per stream and 5.5M in the coupling layers); with the three connectors, 3.96B are trainable.

\begin{figure}[!htbp]
\centering
\includegraphics[width=\textwidth]{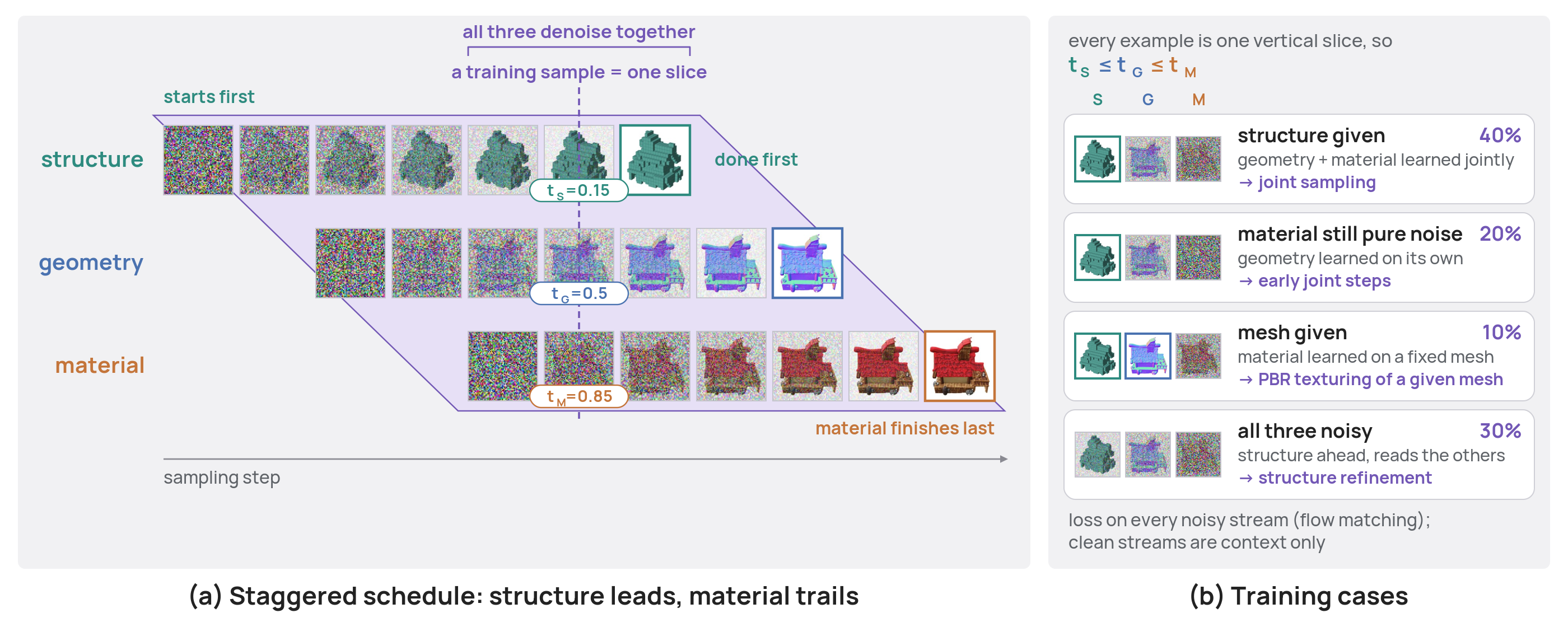}
\caption{\textbf{Asynchronous timestep schedule:} structure leads, geometry follows, and material finishes last. A vertical slice fixes the noise levels of all three streams in one training example. The right panel shows four training cases; clean streams provide context and noisy streams receive the flow-matching loss.}
\label{app:fig:figma_async_schedule}
\end{figure}

\paragraph{Asynchronous timesteps.} The streams depend on each other in a fixed order: geometric detail lives on the sparse structure, and material is attached to the geometry. We therefore sample timestep triples that respect $t_S \le t_G \le t_M$ (Figure~\ref{app:fig:figma_async_schedule}). Structure leads and is the least noisy, geometry follows, and material finishes last. A vertical slice through the schedule fixes the three noise levels of one training example; streams at $t=0$ act as clean context, and noisy streams receive the flow-matching loss. A lag class (30\% of examples) pairs a geometry step with a structure step several nodes ahead, which covers the offsets used at inference.

\paragraph{Inference.} At test time the structure stream is sampled first to obtain the sparse voxel coordinates, geometry and material are then denoised jointly on those coordinates, and a final pass refines the material by sampling it again from noise on the finished geometry. The same weights also texture a given mesh by holding the structure and geometry streams clean.

\FloatBarrier

\section{Details of Training}
\label{app:sec:training}
\begin{table}[!htbp]
\centering
\footnotesize
\caption{\textbf{Training stages:} the structure stream is trained longest. All stages use AdamW, bf16, and EMA 0.9999. GPUs are H200 per stream network (stages 1--2) or for the whole model (stage 3); GPU-hours are stage totals, as wall-clock upper bounds that include restarts.}
\label{app:tab:stages}
\setlength{\tabcolsep}{3pt}\renewcommand{\arraystretch}{1.18}%
\setlength{\aboverulesep}{0pt}\setlength{\belowrulesep}{0pt}\setlength{\extrarowheight}{1pt}%
\begin{tabularx}{\linewidth}{>{\raggedright\arraybackslash}p{1.9cm} >{\raggedright\arraybackslash}X >{\raggedright\arraybackslash}X >{\raggedright\arraybackslash}p{2.5cm} c >{\raggedright\arraybackslash}p{2.3cm} c c}
\toprule
Stage & Trainable & Init. & Steps & Batch & Learning rate & GPUs & GPU-h \\
\midrule
1~Connector alignment & connectors, ROAD head & TRELLIS.2 (frozen) & 20k & 256 & $10^{-4}$, warmup 100 & 16 & 0.8k \\
2~Stream training & each stream (1.32B) & stage 1 & structure 306k, geometry and material 300k & 256 & $2{\times}10^{-5}$, decay over the last 6k & 16--32 & 18.4k \\
\midrule
3~Joint training (joint variant) & joint DiT (3.96B) & stage 2 & 30k & 256 & $10^{-5}$, decay last 3k & 32 & 5.2k \\
\bottomrule
\end{tabularx}
\end{table}

\paragraph{Optimization.} We use AdamW ($\beta=(0.9, 0.95)$, weight decay 0.01) in bf16 with DeepSpeed ZeRO-1 and fp32 gradient accumulation, gradient-norm clipping at 1.0 together with the adaptive clipping of TRELLIS.2, and an EMA with decay 0.9999 and warmup. Flow-matching timesteps are drawn from a logit-normal distribution (mean 1, scale 1) for the structure stream and uniformly for the geometry and material streams, as in TRELLIS.2. For classifier-free guidance the whole condition is dropped with probability 0.1; independently, DINOv3 tokens are dropped with probability 0.3, which keeps the Qwen3-VL path informative for images, and Qwen3-VL image tokens with probability 0.1; in joint training the geometry stream always receives the full condition. The structure stream adds the ROAD alignment loss~\citep{luo2026roadreciprocalobjectivealignmentdiscriminative} in stages 1 and 2 (projection weight 0.5, optimal-transport weight 0.1). In joint training, 30\% of examples belong to the lag class, which pairs a geometry timestep with a structure timestep 3--11 sampling nodes ahead. The released model used about 19k H200 GPU-hours (stages 1 and 2).

\paragraph{Training.} The three trained streams are fused into the joint DiT and trained jointly on the full pool for 30k steps with the asynchronous schedule (batch 256, learning rate $10^{-5}$, final 3k-step decay). The joint variant receives the render composited on black as its Qwen3-VL image input, and the cascaded streams the render with its alpha channel dropped.

\FloatBarrier

\section{Details of the Data}
\label{app:sec:data}
\paragraph{Training pools.} Table~\ref{tab:data} counts the released pool, after a license filter that removed 35.8k assets (2.4\% of the real assets). The structure and geometry streams read the whole pool and the material stream every asset with PBR materials.

\paragraph{Data sources and licenses.} The Sketchfab part of \dobj{} contains only models that their authors made downloadable: 88\% carry a CC~BY license, 9\% another Creative Commons license, and 3\% the Sketchfab standard license. Its second part contains meshes from public code repositories archived by Software Heritage. The released data lists, for every asset, its source identifier, its author or repository, and its license where one is declared, so that each asset can be attributed and used under its own terms.

\paragraph{Evaluation sets.} blip3d-test200 is used only to compare complete models (Section~\ref{sec:exp} and Table~\ref{tab:arch}); development and every probe of Section~\ref{app:sec:analysis} use blip3d-val200. The two sets are built by the same procedure and share no asset. Like blip3d-test200, blip3d-val200 shares no content hash with the training data, contains no asset whose geometry also occurs there (an identical voxel grid, or a structure latent with cosine similarity of 0.95 or more to a training asset), and keeps only assets that pass the render--material audit and that the vision-language judge of Section~\ref{sec:data} scores at 6 or more for structure, texture, and aesthetics. Its 200 assets are again the best-scored asset of each of 200 CLIP clusters, with at most 20 per category, and span 17 categories: figurines, characters, vehicles, weapons, props, and buildings (20 each), machines (17), furniture (16), animals (15), household objects (15), and seven smaller categories. 108 assets are realistic, 80 stylized, and 12 cartoon or pixel art.

\FloatBarrier

\section{Details of the Evaluation}
\label{app:sec:eval}
\paragraph{Baselines.} Every baseline runs its released code and weights with the sampler settings of its release and seed 0, and every method is evaluated at resolution 512. For image-to-3D, each method receives the same $1024^2$ render, whose alpha channel masks the object. TRELLIS.2-4B runs its 512 pipeline: BLIP-3D generates geometry and material latents at resolution 512 and the reference assets are decoded from latents of the same resolution, so the three are compared at one resolution. Hunyuan3D 2.1 runs its shape model at the released settings and its paint model with six views at resolution 512, the settings of its released demo. For text-to-3D, TRELLIS-text-XL uses the sampler settings of its released pipeline; TIGON runs in text-only mode with the sampler of its released demo (35 steps, guidance 3), and the two captions for which its mesh export fails are left out of its averages ($n=198$); and ShapeLLM-Omni (7B) uses its released prompt template and sampling settings (top-$k$ 8192, top-$p$ 0.7, temperature 0.7), with its voxel tokens decoded by the structured-latent model of TRELLIS-text-XL. For the pipelines that generate an image first, Z-Image-Turbo produces one $1024^2$ image per caption (9 steps, no guidance, seed 0), and TRELLIS.2 or Hunyuan3D 2.1 lifts it with the settings above after its own background removal. For multi-view-to-3D, TRELLIS (TRELLIS-image-large) runs its released multi-image mode, which conditions each sampling step on one of the views in turn, with the sampler settings of its release, on the same four views that BLIP-3D receives (Table~\ref{tab:multiview}). The decoded-reference row of that table passes the decoded reference asset through the same alignment, rendering, and scoring as a model output; it gives the ceiling that decoding and rendering leave.

\begin{table}[!htbp]
\centering
\footnotesize
\caption{\textbf{Sampler settings:} text uses more steps and stronger guidance than image input. Settings used for all reported results (seed 0, EMA weights). CFG is applied only inside the listed interval of $t$; for text the material stream relies on the condition mainly at high noise, so its guidance window is $[0.9, 1]$.}
\label{app:tab:sampler}
\setlength{\tabcolsep}{4pt}\renewcommand{\arraystretch}{1.18}%
\setlength{\aboverulesep}{0pt}\setlength{\belowrulesep}{0pt}\setlength{\extrarowheight}{1pt}%
\begin{tabularx}{\linewidth}{l l C C C C C}
\toprule
Input & Stream & Steps & CFG & CFG interval & Rescale & Time shift \\
\midrule
\multirow{3}{*}{Image} & structure & 12 & 7.5 & [0.6, 1.0] & 0.7 & 5 \\
 & geometry & 12 & 7.5 & [0.6, 1.0] & 0.5 & 3 \\
 & material & 12 & 1.0 & [0.6, 0.9] & 0.0 & 3 \\
\midrule
\multirow{3}{*}{Text} & structure & 24 & 10.0 & [0.6, 1.0] & 0.7 & 5 \\
 & geometry & 12 & 7.5 & [0.6, 1.0] & 0.5 & 3 \\
 & material & 24 & 7.5 & [0.9, 1.0] & 0.5 & 5 \\
\bottomrule
\end{tabularx}
\end{table}

\paragraph{Inference.} Table~\ref{app:tab:sampler} lists the sampler settings. Image-conditioned settings follow the released TRELLIS.2 samplers; text conditioning uses more steps and stronger guidance for the structure and material streams. The joint variant samples the structure stream first, then denoises geometry and material jointly and refines the material (Section~\ref{app:sec:fused}); the joint models of the data ablation (Q4) are sampled without this refinement, so their material takes the 12 joint steps.

\paragraph{Evaluation renders.} All renders are $512^2$, and each metric uses one renderer for every method and for the reference assets. For text-to-3D, each asset is rendered from four views (yaw $0^\circ$, $90^\circ$, $180^\circ$, and $270^\circ$ at pitch $30^\circ$, field of view $40^\circ$) on a white background. For material on reference geometry, every method textures the reference geometry in its native input format (its structured latent for BLIP-3D, its mesh for TRELLIS.2 and Hunyuan3D 2.1), and the result is rendered by the standardized renderer of Table~\ref{tab:image}. An asset is scored only if the silhouette of its standardized render matches the reference silhouette (IoU of at least 0.9 in every view); one test asset does not, hence $n=199$. For geometry, the facing direction of a reference asset is an arbitrary authoring choice that no method can infer from the image, so every prediction is aligned the same way: a search over 24 rotations about the vertical axis, followed by rigid ICP.

\paragraph{Significance of KD-DINOv2 and FD-point.} Both metrics compare the set of generated assets with the set of reference assets and have no per-case score, so their daggers in Table~\ref{tab:text} come from a paired randomization test: the outputs of the two models are swapped for a random subset of the test cases, the four renders of a case together, and the observed difference is compared with the differences of 10{,}000 such draws ($p<.001$ against every single-stage baseline in both metrics).

\paragraph{Human preference.} Five annotators take part in a preference study. We draw 50 image cases and 50 text cases from blip3d-test200 at random with a fixed seed, without selection, and every annotator answers all of them, which gives 250 choices per task. The annotators are members of our research group. In each case the annotator picks the preferred asset among the compared models, which are shown without their names and in an order shuffled per case. For images, BLIP-3D receives 150 choices (60.0\%), TRELLIS.2 46 (18.4\%), and Hunyuan3D 2.1 54 (21.6\%). For text, BLIP-3D receives 167 (66.8\%), TRELLIS-text-XL 36 (14.4\%), TIGON 36 (14.4\%), and ShapeLLM-Omni 11 (4.4\%).

\FloatBarrier

\section{Details of the Analysis}
\label{app:sec:analysis}
This section reports the study behind BLIP-3D. Q1--Q3 probe the trained generator at inference time, and Q4 and Q5 retrain it with different data or a different architecture. The probes take two forms. \emph{Output probes} change the condition, by removing one encoder or editing the prompt, and score the generated assets. \emph{Guidance probes} measure how the condition steers a single denoising step: a reference latent $x_0$ is noised to $x_t=(1-t)x_0+t\epsilon$ at $t\in\{0.9, 0.6, 0.3\}$, and the guidance $g=v(x_t\mid c)-v(x_t\mid\emptyset)$ is the part of the predicted velocity that the condition $c$ contributes ($\emptyset$ is the null condition of classifier-free guidance). We change one component at a time (an encoder's tokens, a set of cross-attention heads, or the caption) and measure how $g$ changes. All probes use blip3d-val200 with paired comparisons. Section~\ref{app:sec:probe_setup} gives the probe setup and the checkpoints, and each question ends with its complete measurements.

\subsection{Probe setup}
\label{app:sec:probe_setup}
\paragraph{Setup.} All guidance probes use the structure, geometry, and material streams of the released model (Table~\ref{app:tab:stages}) and the reference latents of blip3d-val200. For each object and $t\in\{0.9, 0.6, 0.3\}$ we form $x_t=(1-t)x_0+t\epsilon$ with a fixed seed, so that every condition is evaluated on the same input. The material stream receives the reference geometry as in training. Image guidance uses the object's input view and the image null condition; caption guidance uses the object's long caption, its own prompt template, and the text null condition. Encoder removal drops that encoder's tokens from the condition, as in the modality dropout of training.

\paragraph{Heads.} Attribution patching~\citep{kramár2024atpefficientscalablemethod} estimates the effect of each head by a first-order expansion of the surviving guidance $m=\langle v(x_t\mid c)-v(x_t\mid\emptyset), g\rangle/\|g\|^2$ (clean run $m=1$) when the head's output is moved to its output under the null condition. The estimates select the head sets of Q2; all reported effects come from actually replacing the outputs. Head usage (Figure~\ref{app:fig:head_usage}) and the attention/write split (Figure~\ref{app:fig:attention_write}) use the norm-based view of attention~\citep{kobayashi2020attentionweightanalyzingtransformers}: a condition token's contribution to a head's output is its attention weight times the norm of its value after the output projection.

\paragraph{Caption retrieval.} For Figure~\ref{app:fig:caption_retrieval}, each of 64 objects is paired with the caption of every object (each caption with its own template) on the object's own noised latent, giving a $64\times64$ matrix of guidance cosines per stream and noise level.

\paragraph{Checkpoints.} All probes use the released model: encoder removal (Q1), the output probes of Q3 (noun localization, part binding, token transplant), and the guidance probes.

All tests are paired over the same objects; $p$ values come from paired $t$-tests unless McNemar is stated.

\subsection{Q1: Do image- and text-to-3D require different input encoders?}
\label{app:sec:rq_cond}

\paragraph{Dense features carry shape.} We remove one encoder's tokens at inference, as the modality dropout of training does (Table~\ref{tab:abl_cond}). Without DINOv3, geometry collapses: F@0.01 falls from .658 to .481 with one view, and as sharply with four. Because training already drops DINOv3 for 30\% of the examples, the model has learned to generate from Qwen3-VL alone; the collapse therefore shows that the Qwen3-VL image tokens lack the spatial detail that shape requires. Qwen3-VL, which training drops for 10\% of the examples, in turn improves material: without it, every material metric falls with one view (LPIPS .171 $\to$ .182, PSNR $-$0.36\,dB, $p<10^{-4}$), while geometry changes little. Additional views improve both geometry and material, consistent with Section~\ref{sec:rq_mv}.

\begin{figure}[!htbp]
\centering
\includegraphics[width=\textwidth]{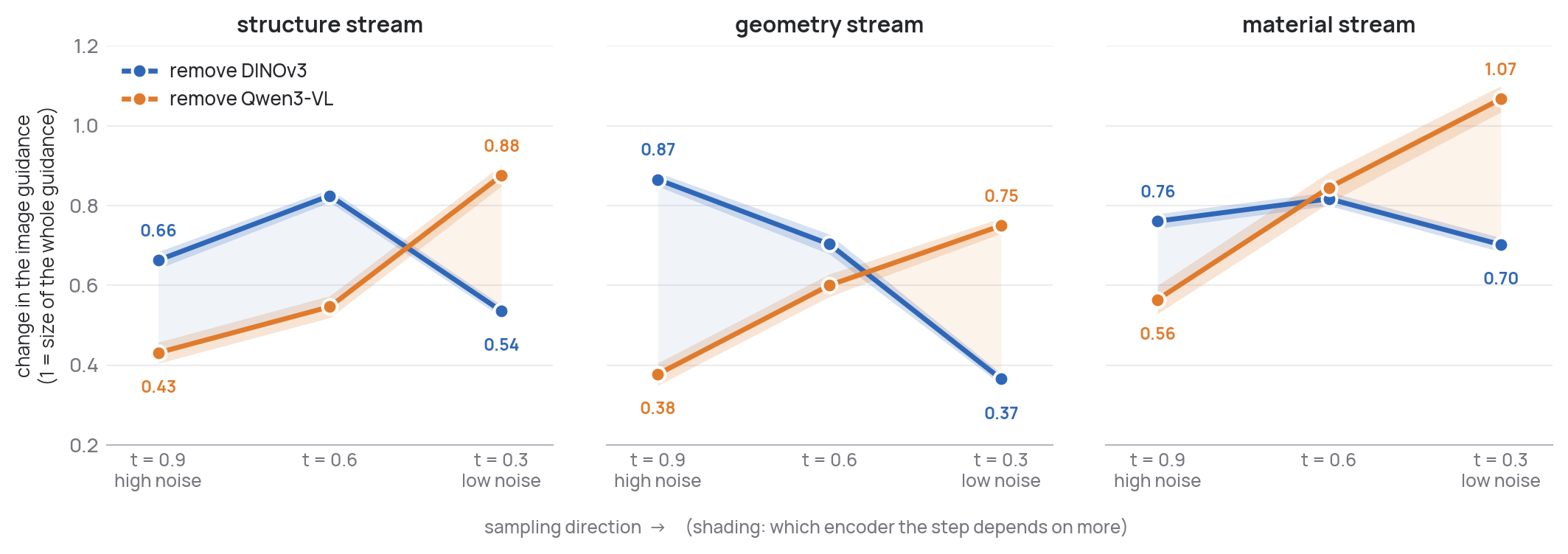}
\caption{\textbf{Encoders by noise level:} DINOv3 leads at high noise and Qwen3-VL at low noise. Change in the image guidance when one encoder's tokens are removed, as a fraction of the guidance itself ($\|g-g_{\setminus e}\|/\|g\|$), on reference latents of blip3d-val200 noised to $t$ ($n=200$; bands: 95\% intervals). Shading marks the encoder that the step depends on more.}
\label{app:fig:noise_stage}
\end{figure}

\paragraph{The two encoders act at different noise levels.} Removing one encoder changes the image guidance by $\|g-g_{\setminus e}\|/\|g\|$, where $g_{\setminus e}$ is the guidance without encoder $e$ (Figure~\ref{app:fig:noise_stage}). At high noise ($t=0.9$), where the coarse shape is laid out, the guidance depends more on DINOv3 in all three streams; at low noise ($t=0.3$), where details are refined, it depends more on Qwen3-VL. This matches the output probes: DINOv3 determines geometry, and Qwen3-VL contributes to material.

\begin{figure}[!htbp]
\centering
\includegraphics[width=.65\textwidth]{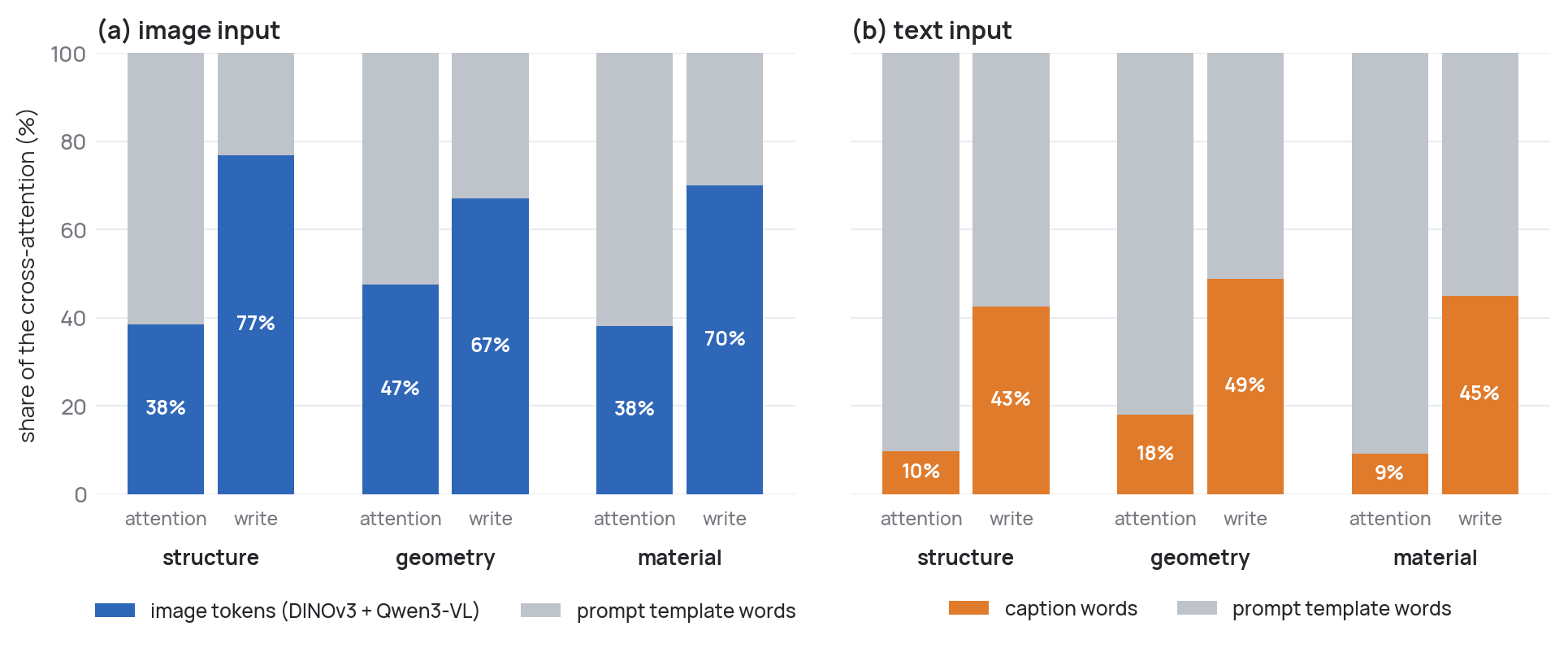}
\caption{\textbf{Attention vs.\ write:} attention mass understates the content tokens. Share of the cross-attention that each kind of condition token receives (\emph{attention}) and share of what the heads write into the latent tokens (\emph{write}: attention weight times the norm of the projected value), averaged over heads, blocks, noise levels, and 200 objects. (a) Image input: image tokens of DINOv3 and Qwen3-VL against the prompt-template tokens. (b) Text input: caption words against the template.}
\label{app:fig:attention_write}
\end{figure}

\paragraph{Content tokens dominate what the heads write.} Much of the cross-attention goes to the prompt-template tokens of the Qwen3-VL input, yet the image and caption tokens supply most of what the heads write into the latent tokens, measured as attention weight times the norm of the projected value~\citep{kobayashi2020attentionweightanalyzingtransformers} (Figure~\ref{app:fig:attention_write}). We therefore measure heads by what they write rather than by where they attend.
\rqanswer{Yes. Image-to-3D needs both encoders and text-to-3D only Qwen3-VL. Image geometry needs dense, spatially indexed features, which a vision-language encoder lacks: DINOv3 carries shape and dominates the high-noise steps, and Qwen3-VL adds material detail and dominates the low-noise steps.}

\paragraph{Complete measurements: encoder removal.} Without DINOv3, F@0.01 falls from .658 to .481 with one view and from .754 to .506 with four ($p<10^{-35}$). Without Qwen3-VL, every material metric falls with one view: LPIPS rises by .011, PSNR falls by 0.36\,dB, and SSIM by .013 ($p<10^{-4}$), and CLIP-I falls by .002 ($p=.011$). Geometry changes little: F@0.01 falls by .014 with one view ($p=.06$) and by .021 with four ($p=.014$). Four views improve every geometry and material metric over a single image ($p<10^{-4}$).

\paragraph{Complete measurements: guidance by noise level.} Fraction of the image guidance changed by removing DINOv3 vs.\ Qwen3-VL, for the structure, geometry, and material streams: at $t=0.9$, 0.66 vs.\ 0.43, 0.87 vs.\ 0.38, and 0.76 vs.\ 0.56; at $t=0.3$, 0.54 vs.\ 0.88, 0.37 vs.\ 0.75, and 0.70 vs.\ 1.07.

\paragraph{Complete measurements: attention and write shares.} Averaged over the three streams, the image tokens of both encoders receive 43\% of the cross-attention and supply 72\% of what the heads write; with a caption, the caption words receive 14\% of the attention and supply 46\% of the output (Figure~\ref{app:fig:attention_write}).

\FloatBarrier

\subsection{Q2: Do image- and text-to-3D use the same parts of the generator?}
\label{app:sec:rq_heads}

\begin{figure}[!htbp]
\centering
\includegraphics[width=\textwidth]{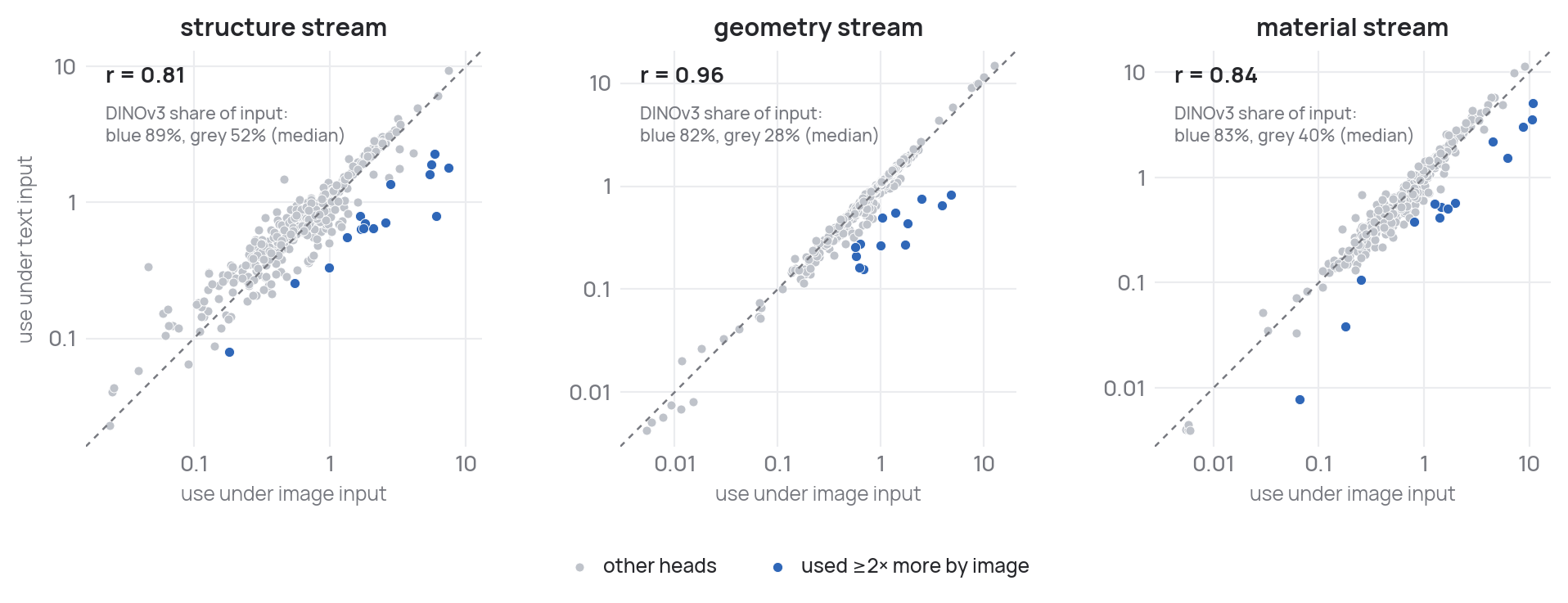}
\caption{\textbf{Head usage:} images and captions use the same heads. Each point is one of the 360 cross-attention heads of a stream; the axes give the head's output norm under an object's image and under its caption, each divided by its mean over heads (log scale; $n=200$). Blue: heads used at least twice as much under the image, which take most of their input from DINOv3 tokens (medians in each panel). The dashed line marks equal use.}
\label{app:fig:head_usage}
\end{figure}

\paragraph{Head usage.} Each stream has $30\times12=360$ cross-attention heads. We measure how strongly each head is used, as the norm of its output, under an object's image and under its caption (Figure~\ref{app:fig:head_usage}). Usage under the two inputs is highly correlated (mean $r=.87$ over the three streams), so the heads that an image uses are, by and large, the heads that a caption uses. The exceptions lie on one side of the diagonal: in each stream, about 15 heads are used at least twice as much under an image, and these heads take most of their input from DINOv3 tokens. No comparable set of heads is specific to text.

\paragraph{Switching heads off.} Because usage is correlational, we also switch heads off (Figure~\ref{fig:backbone}b). Attribution patching~\citep{kramár2024atpefficientscalablemethod} selects four sets of 20 heads per stream: \emph{image-only}, \emph{text-only}, \emph{shared}, and \emph{random}. Each set is switched off by replacing the heads' outputs with their outputs under the null condition, and we report the fraction of the guidance lost. The image-only heads remove about half of the image guidance (56\% on average) and a tenth of the text guidance (11\%), while the text-only heads remove a fifth of the text guidance and a tenth of the image guidance.

\paragraph{Implication.} Images thus have a dedicated path, a few heads that read DINOv3, on top of a backbone shared with text, and text is carried by the shared backbone. Image training therefore also trains most of the machinery that text uses, which is what the DINOv3 dropout of training exploits (Q3), and the collapse of image geometry without DINOv3 (Q1) corresponds to silencing the image-only path.
\rqanswer{Yes. Images and text use the same cross-attention heads, and images add a few heads that read DINOv3; switching these heads off removes about half of the image guidance and a tenth of the text guidance.}

\paragraph{Complete measurements: head usage and head sets.} The correlation of head usage under image and caption is $r=.81$, .96, and .84 for the structure, geometry, and material streams. The heads used at least twice as much under an image take a median of 86\% of their output from DINOv3 tokens, against 40\% for the other heads. Guidance lost, $1-\langle g',g\rangle/\|g\|^2$ with $g'$ the guidance with the set switched off ($n=60$ objects at three noise levels), for structure, geometry, and material: image-only heads remove 56\%, 47\%, and 65\% of the image guidance and 10\%, 4\%, and 20\% of the text guidance; text-only heads remove 19\%, 15\%, and 26\% of the text guidance and 11\%, 6\%, and 10\% of the image guidance; the shared set removes 63\% and 73\% of the image guidance and 27\% and 40\% of the text guidance in the structure and material streams.

\FloatBarrier

\subsection{Q3: What makes BLIP-3D follow compositional prompts?}
\label{app:sec:rq_textpath}

\begin{figure}[!htbp]
\centering
\includegraphics[width=\textwidth]{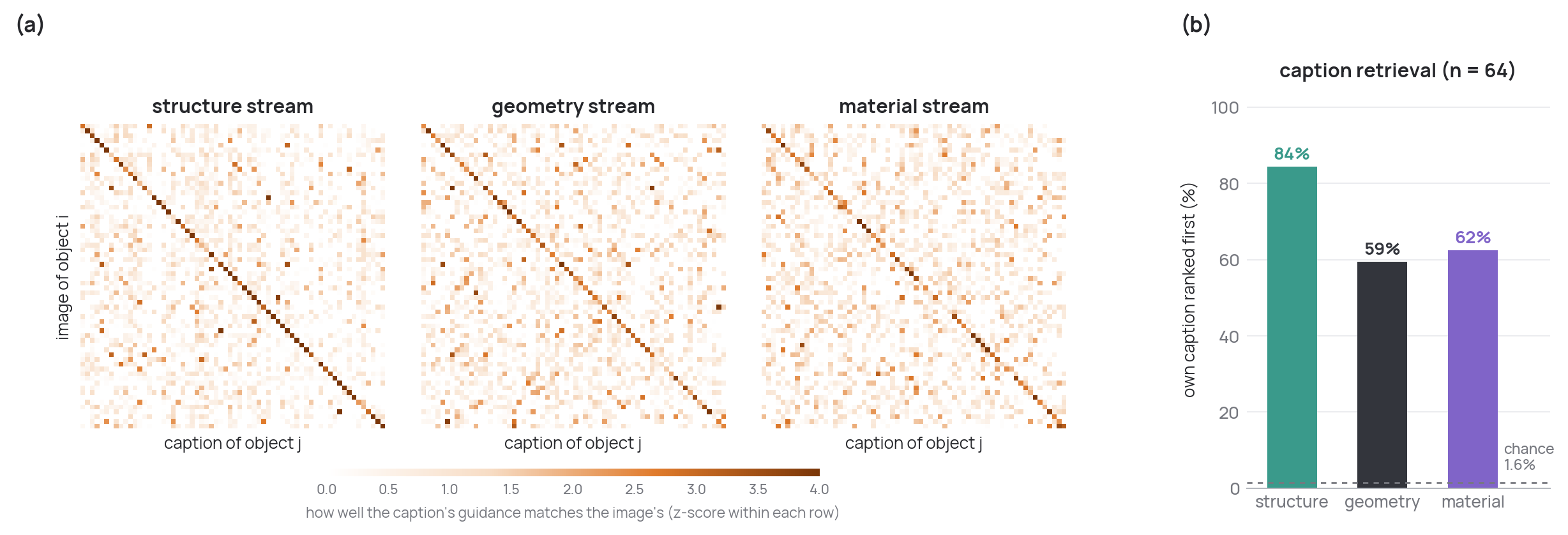}
\caption{\textbf{Caption retrieval:} a caption's guidance identifies its own object. (a) Cosine between the guidance of the image of object $i$ (rows) and the guidance of the caption of object $j$ (columns), computed on the noised latent of object $i$ and averaged over $t\in\{0.9,0.6,0.3\}$; each row is standardized so that its best match stands out, and the diagonal is the object's own caption. (b) How often the best-matching caption is the object's own (64 objects; dashed line: chance).}
\label{app:fig:caption_retrieval}
\end{figure}

\begin{figure}[!htbp]
\centering
\includegraphics[width=\textwidth]{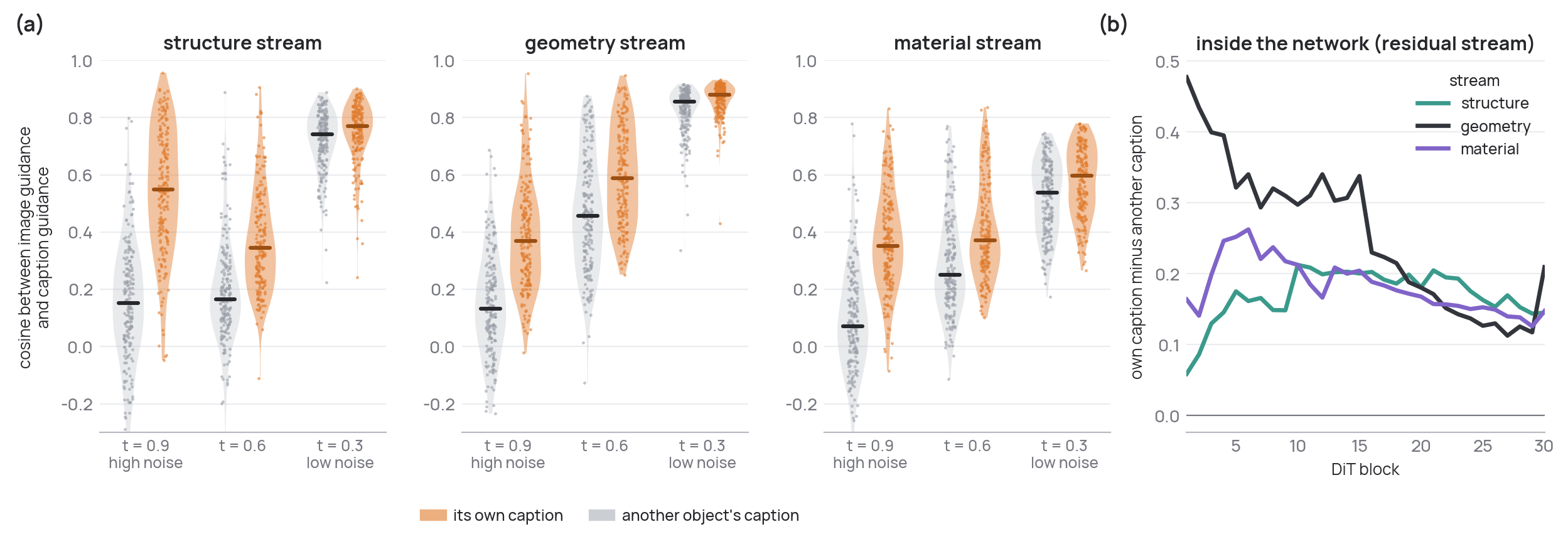}
\caption{\textbf{Caption--image alignment:} captions push the generator toward their own object. (a) Cosine between the image guidance and the caption guidance on the same noised latent, for the object's own caption (orange) and for another object's caption (grey); $n=200$, bars mark medians. (b) The same comparison inside the network: cosine between the changes that the image and the caption cause in the residual stream after each block, own caption minus another object's caption, averaged over noise levels.}
\label{app:fig:text_image_align}
\end{figure}

\paragraph{A caption steers the generator toward its own object.} On the same noised latent, the guidance of an object's own caption is closer to the guidance of its image than the guidance of another object's caption, in all three streams and at all noise levels (Figure~\ref{app:fig:text_image_align}). The direction is specific enough to identify the object: among 64 objects, the caption whose guidance best matches an image's guidance is the object's own for 68\% of images on average over the three streams, against a chance level of 1.6\% (Figure~\ref{app:fig:caption_retrieval}).

\paragraph{Text matches the vision-language half of an image.} A caption's pooled condition retrieves the Qwen3-VL part of its own image's condition about as often as the image's own DINOv3 part does, and the DINOv3 part much less often. A caption therefore conditions the generator like the vision-language half of an image. This is the reason training drops DINOv3 tokens: image examples then also train the path that text uses.

\begin{figure}[!htbp]
\centering
\includegraphics[width=\textwidth]{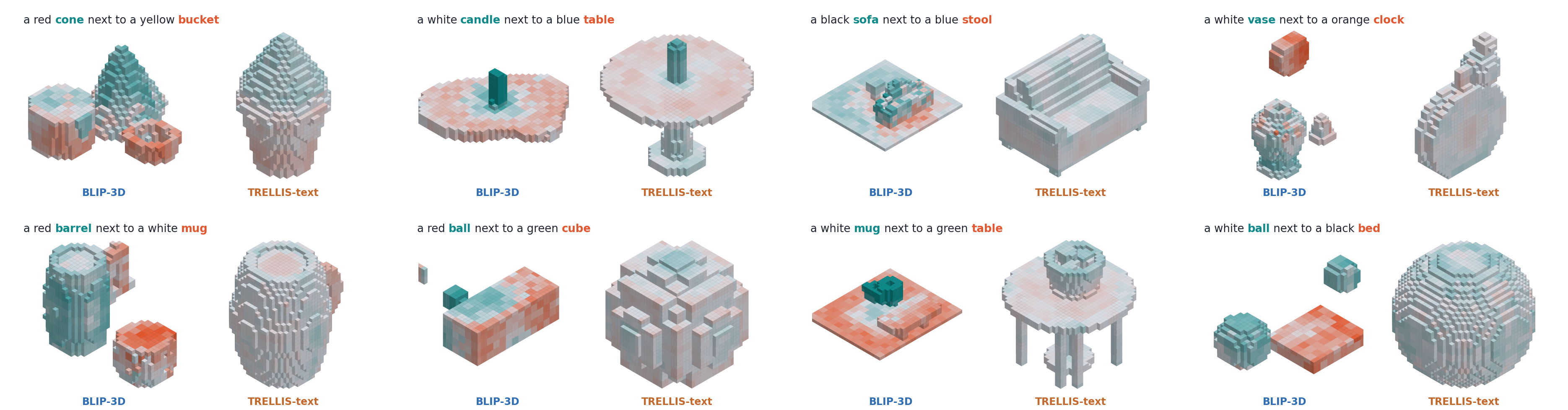}
\caption{\textbf{Noun localization:} BLIP-3D attends to each named object separately. Structure-stream cross-attention to the two nouns of each prompt, painted onto the generated occupancy: a voxel takes the color of the noun it attends to more (teal: first noun, coral: second noun, grey: no preference). TRELLIS-text attends to all voxels alike and often fuses both objects into one shape. Eight prompts drawn at random from the 100.}
\label{app:fig:noun_seg}
\end{figure}

\paragraph{Nouns are localized.} On 100 prompts of the form ``a \emph{color} \emph{object} next to a \emph{color} \emph{object}'', we paint the structure stream's attention to each noun onto the generated shape (Figure~\ref{app:fig:noun_seg}). In BLIP-3D the two noun maps are anti-correlated, so each noun attends to its own object, whereas in TRELLIS-text they are positively correlated. BLIP-3D accordingly builds two separate objects nearly four times as often as TRELLIS-text (79\% vs.\ 21\%).

\begin{figure}[!htbp]
\centering
\includegraphics[width=\textwidth]{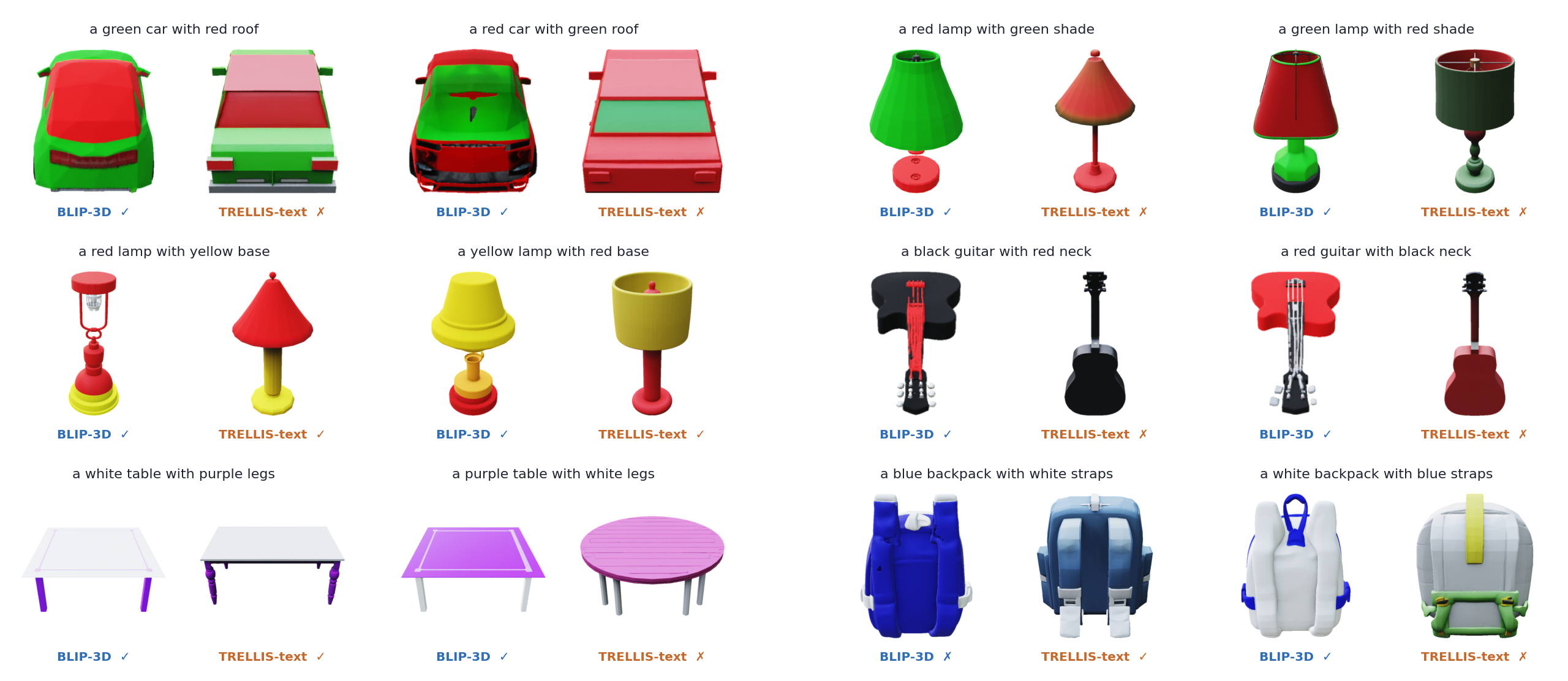}
\caption{\textbf{Part binding:} BLIP-3D binds each color to its part rather than to a prior. Each prompt is shown with its color-swapped twin; one render per asset, seed 0. Check marks are the verdicts of the Qwen3.6-27B judge, which names the colors of the part and of the body from four renders. Six of the 40 pairs, drawn at random.}
\label{app:fig:part_binding}
\end{figure}

\paragraph{Attributes are bound to parts.} We test binding with 40 pairs of prompts of the form ``a \emph{color$_1$} \emph{object} with \emph{color$_2$} \emph{part}'', each paired with the prompt that swaps the two colors (\eg a green mug with a yellow stripe, a yellow mug with a green stripe), so that a model cannot pass by following a prior such as dark wheels. Two vision-language judges, Claude and Qwen3.6-27B, each shown four renders of an asset without the model name, name the colors of the part and of the body; they give the same verdict for 93\% of the 320 assets (Cohen's $\kappa=.84$; Table~\ref{app:tab:binding}), and the text reports Claude's verdicts. BLIP-3D gets both colors right for 90\% of the 80 prompts, TRELLIS-text for 58\% (Figure~\ref{app:fig:part_binding}). The two pipelines of Table~\ref{tab:text} that generate an image first get both colors right for 63\% and 68\% of the prompts and fail on largely the same prompts (20 shared among the 30 and 26 that they get wrong), whichever model lifts the image to 3D, which points to the generated image as the source of the error.

\begin{table}[!htbp]
\centering
\small
\caption{\textbf{Part--body color binding:} BLIP-3D gets both colors right more often than a text-only model and than pipelines that generate an image first, under two independent judges. 40 color-swapped prompt pairs (80 prompts); each judge sees four renders of an asset without the model name. \emph{Both}: both colors right; \emph{Pair}: both prompts of a pair right; \emph{Agreement}: share of prompts on which the two judges give the same verdict. $^\dagger$\,McNemar $p<.01$ against every other model.}
\label{app:tab:binding}
\setlength{\tabcolsep}{6pt}\renewcommand{\arraystretch}{1.18}%
\setlength{\aboverulesep}{0pt}\setlength{\belowrulesep}{0pt}\setlength{\extrarowheight}{1pt}%
\begin{tabular}{l cc cc c}
\toprule
 & \multicolumn{2}{c}{Claude} & \multicolumn{2}{c}{Qwen3.6-27B} & \\
\cmidrule(lr){2-3}\cmidrule(lr){4-5}
Model & Both$\uparrow$ & Pair$\uparrow$ & Both$\uparrow$ & Pair$\uparrow$ & Agreement \\
\midrule
\rowcolor{oursrow} BLIP-3D & \textbf{90\%}$^\dagger$ & \textbf{88\%}$^\dagger$ & \textbf{90\%}$^\dagger$ & \textbf{83\%}$^\dagger$ & 93\% \\
TRELLIS-text & 58\% & 45\% & 55\% & 38\% & 90\% \\
Z-Image\,$\to$\,TRELLIS.2 & 63\% & 40\% & 66\% & 48\% & 94\% \\
Z-Image\,$\to$\,Hunyuan3D 2.1 & 68\% & 48\% & 66\% & 45\% & 96\% \\
\bottomrule
\end{tabular}
\end{table}

\begin{figure}[!htbp]
\centering
\includegraphics[width=\textwidth]{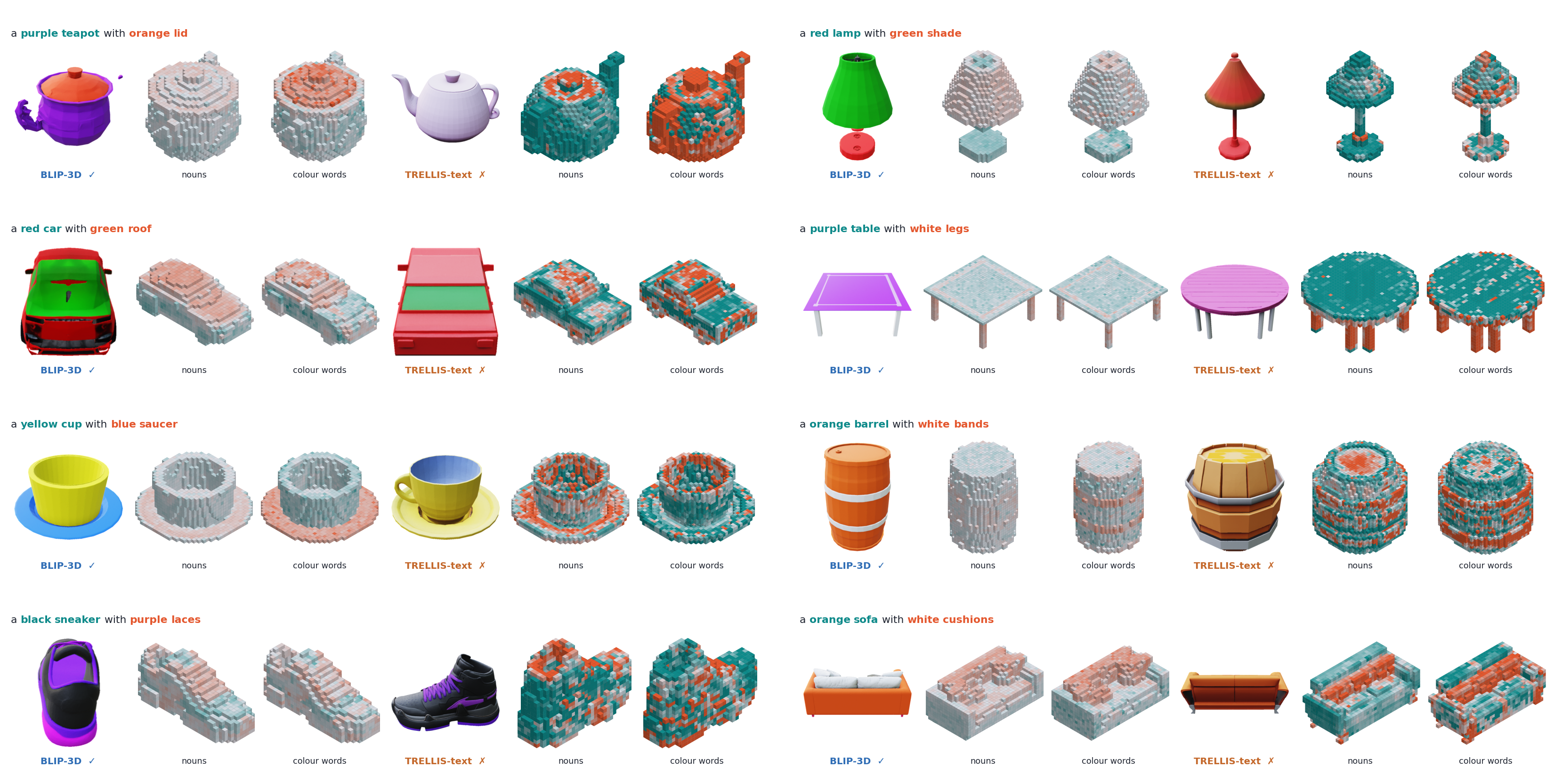}
\caption{\textbf{Color-word attention:} in both models each color word attends to the region of its own noun. For each prompt, the generated asset and the material-stream attention painted onto its occupancy, for the two nouns and for the two color words (teal: the object's word, coral: the part's word, grey: neither); check marks are the verdicts of the Qwen3.6-27B judge on both colors. Eight of the 33 prompts that, by this judge, BLIP-3D renders correctly and TRELLIS-text does not: TRELLIS-text attends to the right part and still paints it the wrong color.}
\label{app:fig:part_attention}
\end{figure}

\paragraph{The binding lies in the condition tokens.} In both models the attention to a color word follows the region of its noun (Figure~\ref{app:fig:part_attention}), so TRELLIS-text attends to the right part and still paints it the wrong color; the difference lies in the condition tokens. A linear probe on the part noun's token recovers the part's own color about equally well from BLIP-3D's condition and from CLIP, but the object's color leaks into the token for 28\% of prompts in BLIP-3D against 91\% in CLIP, whose token is dominated by the first color of the prompt. An intervention shows that the generator reads this binding: replacing only the part noun's condition tokens with those of the color-swapped twin prompt gives the part the object's color for 21\% of prompts, against 6\% without any replacement, and replacing them together with the color word for 78\%, against 59\% for the color word alone, while replacing the object noun or the word ``with'' has no effect.
\rqanswer{Its text tokens: the composition is already in them, and the generator reads it. Qwen3-VL binds each attribute to its noun inside the tokens, where CLIP tokens carry the prompt's first color. The generator attends to each noun at its own 3D region, so named objects come out separate; pipelines that generate an image first lose the binding in the image.}

\paragraph{Complete measurements: caption guidance.} The object's own caption is closer to the image guidance than another object's caption in every stream and at every noise level (paired $t\ge14$, $n=200$). Caption retrieval among 64 objects at rank one: 84\%, 59\%, and 62\% for the structure, geometry, and material streams (top five: 98\%, 95\%, and 84\%). Retrieval of the Qwen3-VL part of the image condition by the caption's pooled condition among 200 objects: 86\%, 82\%, and 82\%, against 88\%, 80\%, and 73\% for the image's own DINOv3 part and 63\%, 54\%, and 39\% for the caption retrieving the DINOv3 part (chance 0.5\%).

\paragraph{Complete measurements: nouns and binding.} Mean correlation of the two noun maps: $r=-.46$ in BLIP-3D and $+.16$ in TRELLIS-text ($p<10^{-14}$); two separate objects for 79\% vs.\ 21\% of prompts (McNemar $p<10^{-13}$). Under the Claude judge, both colors are right for 90\% vs.\ 58\% of the 80 binding prompts (McNemar $p<10^{-5}$), and for both prompts of a swapped pair 88\% vs.\ 45\% ($p<.001$); under the Qwen3.6-27B judge the values are 90\% vs.\ 55\% and 83\% vs.\ 38\% (Table~\ref{app:tab:binding}). The two-stage pipelines of Table~\ref{tab:text} get both colors right for 63\% of the prompts with TRELLIS.2 and 68\% with Hunyuan3D 2.1 (McNemar $p<.001$ against BLIP-3D for each), and both prompts of a pair for 40\% and 48\%. The two pipelines get 30 and 26 prompts wrong, and 20 of them are the same prompts (10 expected if the two failed independently), so most errors are already made in the generated image. Over the voxels of each prompt, the contrast between the two color words correlates with the contrast between the two nouns ($r=.45$ in BLIP-3D, $.34$ in TRELLIS-text; the article before each color word gives $-.09$ and $-.03$). Linear probe on the part noun's token (leave-one-pair-out, chance 12.5\%): the part's own color is recovered for 72\% of prompts in BLIP-3D and 78\% in CLIP, and the object's color for 28\% and 91\%. Token transplant from the color-swapped twin: the part takes the object's color for 21\% of prompts with the part noun transplanted (6\% without; McNemar $p=.004$), 59\% with the color word, 78\% with both, and 6\% and 8\% with the object noun and ``with''; the body keeps its color for at least 96\% of prompts in every variant.

\paragraph{Complete measurements: binding judges.} For each model and prompt, the four evaluation renders are tiled into one $768^2$ image, the model name is removed, and the 320 images are shuffled. Each judge receives one image and the same question: name the dominant color of the part and the dominant color of the rest of the object, each with one word from a fixed list of eleven colors, with ``other'' and, for the part, ``absent'' as further answers. A prompt counts as correct when both answers match the prompt. The two judges are Claude (Claude Fable 5) and Qwen3.6-27B (temperature 0); neither sees the prompt's colors or the answers of the other. They give the same verdict for 298 of the 320 images (93\%, Cohen's $\kappa=.84$), and each marks 11 images correct that the other does not, so neither judge is more lenient than the other. Against every other model, BLIP-3D is significantly better under both judges, for both colors and for pairs (McNemar $p<.01$). Table~\ref{app:tab:binding} reports both judges; noun localization, the token transplant, and the check marks in Figures~\ref{app:fig:part_binding} and~\ref{app:fig:part_attention} use the Qwen3.6-27B judge.

\FloatBarrier

\subsection{Q4: What does each data source contribute?}
\label{app:sec:rq_data}

\paragraph{Setup.} We train the joint variant of Q5, which learns all three streams in one run, from the same initialization for 12k steps on three nested mixtures: the TRELLIS data (A), A plus \dobj{} (B), and B plus \dsynth{} (C). We evaluate text-to-3D on 100 rare and 200 common concepts (Table~\ref{tab:abl_data}). Rare concepts have at most five real training assets each and no reference asset, so they are scored by prompt alignment, which detects whether a concept appears at all: matched prompts score far above mismatched ones.

\paragraph{Findings.} Adding \dobj{} raises Uni3D-T on rare concepts, and adding \dsynth{} raises all three alignment scores, with ULIP-T significantly above both A and B. On common concepts, the three mixtures reach the same fidelity to the reference assets.
\rqanswer{Coverage of rare concepts. \dobj{} and \dsynth{} each raise prompt alignment on rare concepts, \dsynth{} on all three scores, while common concepts keep their reference fidelity.}

\paragraph{Complete measurements: training data.} \dsynth{} raises rare-concept ULIP-T from .129 to .150 against A ($p=.001$). On common concepts no metric changes ($p>.1$), including H-CLIP (83.40, 83.27, and 83.31). On common concepts, matched captions score far above mismatched ones (CLIP-T .24 vs.\ .11).

\FloatBarrier

\subsection{Q5: Does fusing the cascaded DiTs into one DiT help?}
\label{app:sec:rq_unified}

\paragraph{Setup.} The joint variant merges the three stream networks into one DiT (Appendix~\ref{app:sec:fused}). Every stream keeps its own weights; fusion adds joint stream attention, a single softmax in which the tokens of each stream also attend to the tokens of the other two, and joint training with an asynchronous timestep per stream. The joint model is initialized from the cascaded streams and trained jointly on the full pool.

\paragraph{The cascade preserves appearance.} The two designs match in geometry, with the joint model slightly ahead on F@0.01 (Table~\ref{tab:arch}). Every appearance-related measure favors the cascade: material on identical geometry, text-to-3D fidelity, and the opposite side with one and with four views. A controlled comparison at equal training steps gives the same result for material and text (complete measurements below).

\paragraph{The added coupling goes unused.} Probing the joint model as in Q1--Q3 shows that material queries place 96\% of their attention mass on material tokens, and restricting the joint softmax to the material tokens changes the denoising error only slightly. The joint network therefore reads the condition as the separate streams do and hardly exchanges information across streams.
\rqanswer{No. Fusion matches the cascade in geometry and lowers material, text, and multi-view fidelity, and the joint DiT barely uses its cross-stream attention, so BLIP-3D keeps the cascade.}

\paragraph{Complete measurements: cascaded vs.\ joint.} The cascade is ahead in material on identical geometry (LPIPS .165 vs.\ .170, $p=.003$), H-CLIP (85.66 vs.\ 85.01, $p=.001$), CLIP-T (26.03 vs.\ 25.24, $p<10^{-5}$), and the opposite side with one view (.804 vs.\ .777, $p<10^{-5}$) and four views (.858 vs.\ .847, $p=.02$). At equal training steps (Table~\ref{app:tab:arch_equal}), continuing the same streams for 15k steps either separately or jointly (blip3d-val200), geometry matches (F@0.01 .658 vs.\ .664, $p=.46$), and the separate streams are ahead in material (LPIPS .172 vs.\ .178, $p=.006$; CLIP-I $p=.003$; PSNR $p=.04$) and text (CLIP-T 25.65 vs.\ 24.77, $p<.001$; 24.71 without the material refinement). In the joint model, material queries place 96\% of their attention on material tokens, 1\% on geometry, and 3\% on structure; and restricting the joint softmax to the material tokens raises the error by at most 7\%.

\begin{table}[!htbp]
\centering
\small
\caption{\textbf{Cascaded vs.\ joint at equal training steps:} the result of Table~\ref{tab:arch} holds. The same streams continue for 15k steps either separately or jointly; blip3d-val200. $^\dagger$\,paired $p<.05$.}
\label{app:tab:arch_equal}
\setlength{\tabcolsep}{8pt}
\begin{tabular}{l c c c}
\toprule
 & \multicolumn{2}{c}{Image-to-3D} & Text-to-3D \\
\cmidrule(lr){2-3}\cmidrule(l){4-4}
Continuation & F@0.01$\uparrow$ & LPIPS$\downarrow$ & CLIP-T$\uparrow$ \\
\midrule
Separate streams & .658 & \textbf{.172}$^{\dagger}$ & \textbf{25.65}$^{\dagger}$ \\
Joint & \textbf{.664} & .178 & 24.77 \\
\bottomrule
\end{tabular}
\end{table}

\FloatBarrier

\FloatBarrier

\section{Details of the Ablations}
\label{app:sec:ablations}
All ablations below use blip3d-val200 ($n=200$) and paired tests.

\begin{table}[!htbp]
\centering
\footnotesize
\caption{\textbf{Reference-free shape alignment:} image--shape scores place all methods close together. Similarity between the input image and the generated asset ($n=200$), computed with the released HY3D-Bench~\citep{hunyuan3d2026hy3dbenchgeneration3dassets} scorers (ULIP-2~\citep{xue2024ulip2scalablemultimodalpretraining} and Uni3D~\citep{zhou2023uni3dexploringunified3d} on 8,192 surface points, geometry only), on the geometry-stage mesh (shape) and on the final exported asset (full).}
\label{app:tab:image_e2e}
\setlength{\tabcolsep}{4pt}\renewcommand{\arraystretch}{1.18}%
\setlength{\aboverulesep}{0pt}\setlength{\belowrulesep}{0pt}\setlength{\extrarowheight}{1pt}%
\begin{tabularx}{\linewidth}{l C C C C}
\toprule
& \multicolumn{2}{c}{Shape} & \multicolumn{2}{c}{Full asset} \\
\cmidrule(lr){2-3}\cmidrule(l){4-5}
Method & ULIP-2$\uparrow$ & Uni3D$\uparrow$ & ULIP-2$\uparrow$ & Uni3D$\uparrow$ \\
\midrule
\rowcolor{oursrow} BLIP-3D & \textbf{.176} & .367 & \textbf{.173} & .355 \\
BLIP-3D (joint) & .175 & .367 & .172 & .352 \\
TRELLIS.2 & .175 & \textbf{.368} & .172 & .355 \\
Hunyuan3D 2.1 & .169 & .366 & .169 & \textbf{.365} \\
\bottomrule
\end{tabularx}
\end{table}

\paragraph{Timestep schedule at inference.} For the joint variant, sampling with synchronous instead of asynchronous timesteps leaves geometry unchanged (F@0.01 .663 vs.\ .667, $p=.29$; measured on the joint model trained from the released streams).

\paragraph{Sampling time.} On 19 val200 assets (one H200, sequential, sampling time only, the first asset discarded as warm-up), the cascaded model takes 3.27\,s on average (median 3.14\,s) with the conditional and unconditional passes batched and unused unconditional passes skipped, and 4.99\,s on the default path that produced the reported results. The joint variant takes 3.22\,s when geometry and material are denoised jointly without refinement and 4.22\,s with the material refinement of the main results, with the same two switches. Both models are the released streams and the joint model trained from them. Joint denoising is faster on small assets and slower on large ones, because every query attends to the tokens of both streams.

\FloatBarrier

\section{Details of the Main Results}
\label{app:sec:results}
Table~\ref{app:tab:image_e2e} adds reference-free image--shape alignment to the image-to-3D comparison.

\paragraph{Three views.} Three views that omit the opposite one raise the DINOv2 similarity of the opposite side from .804 to .842 (+.038, win rate 69\%, $p<10^{-6}$), and four views raise it to .858 (+.054, 76\%, $p<10^{-12}$).

\FloatBarrier